\documentclass[letterpaper]{article} % DO NOT CHANGE THIS
\usepackage{aaai2027}  % DO NOT CHANGE THIS
\usepackage[hyphens]{url}  % DO NOT CHANGE THIS
\usepackage{graphicx} % DO NOT CHANGE THIS
\usepackage{natbib}  % DO NOT CHANGE THIS AND DO NOT ADD ANY OPTIONS TO IT
\usepackage{caption} % DO NOT CHANGE THIS AND DO NOT ADD ANY OPTIONS TO IT
\usepackage{algorithm}
\usepackage{algorithmic}

\usepackage{newfloat}
\usepackage{listings}
\DeclareCaptionStyle{ruled}{labelfont=normalfont,labelsep=colon,strut=off} % DO NOT CHANGE THIS
\floatstyle{ruled}
\newfloat{listing}{tb}{lst}{}
\floatname{listing}{Listing}

\usepackage{booktabs}

\usepackage{amsmath, amssymb, amsfonts, amsthm}
\usepackage{tikz}
\usetikzlibrary{chains, positioning, fit, arrows.meta, shapes.geometric, calc}
\usepackage{multirow}

\newtheorem{theorem}{Theorem}
\newtheorem{definition}{Definition}
\newtheorem{example}{Example}
\newtheorem{lemma}[theorem]{Lemma}

\newcommand{\group}{\mathit{H}}

\title{Learning Notions of Responsibility:\\  From PAC Learnability to Neural Networks and LLMs}
\author {
    Emiliano Lorini\textsuperscript{\rm 1},
    Van-Duy Ngo\textsuperscript{\rm 1},
    Joel Saarinen\textsuperscript{\rm 2}\thanks{Authors are listed in alphabetical order.}
}
\affiliations {
    \textsuperscript{\rm 1}IRIT, CNRS, Toulouse University, France \\
    \textsuperscript{\rm 2}Graz University of Technology, Austria \\
    Emiliano.Lorini@irit.fr, van-duy.ngo@irit.fr, joel.saarinen@tugraz.at
}

\begin{document}

\maketitle

\begin{abstract}
Responsibility is one of the more pivotal notions that AI systems must understand to be able to assess the ethical implications of their own and others' behaviors.  
Yet, in spite of its importance, the computational and learning-theoretic properties of responsibility attribution remain less understood. 
We study three formal notions of responsibility in Boolean games and ask whether these notions can be learned from labeled examples.
We define an embedding of Boolean game instances into fixed-dimensional binary vectors and establish a precise (PAC) learnability landscape across goal formula classes of differing logical complexity. 
Our results suggest that structural restrictions on goal formulas is not only a modeling convenience but a necessary condition for tractability. 
On the empirical side, we compare a lightweight feedforward neural network against fine-tuned large language models on a responsibility classification task. 
Our experimental results align with our theoretical findings on the PAC learnability regarding each notion of responsibility by lightweight models, while best-performing open-source LLMs struggle to achieve any comparatively meaningful results.
\end{abstract}

% Uncomment the following to link to your code, datasets, an extended version or similar.
% You must keep this block between (not within) the abstract and the main body of the paper.
\begin{links}
    \link{Code}{https://github.com/thebugcreator/learning_responsibility_notions}
    
\end{links}

\section{Introduction}
As AI systems gain more autonomy and are entrusted with increasingly important tasks, the need to ensure that they can assess the social, ethical, and normative consequences of their own actions, as well as those of others, becomes paramount. One way to address this concern is to ensure that AI systems understand many of the ethically and normatively relevant notions involved in everyday interactions. Responsibility is one such pivotal notion whose conception by generative AI systems appears to diverge most sharply from that of humans. For instance, when explicitly asked to assign responsibility in collaborative tasks, LLMs tend to rely on actual contributions rather than the counterfactual reasoning used by humans \cite{Xiang2025}, and state-of-the-art reasoning models achieve only about half accuracy when identifying the agent responsible for a task failure \cite{Zhang2025}. Moreover, LLMs exhibit broader limitations in ethical and legal reasoning \cite{Almeida2024} and display patterns of moral reasoning that diverge substantially from humans \citep{Sachdeva2025}, \citep{Samway2025}. 
In each case, it is arguably the ability to anticipate and attribute responsibility, and thus understand it, that serves as the lens through which an AI system can render both its own behavior and that of others normatively and ethically legible, and therefore open itself to blame, praise, correction, and reparation.

The concept of responsibility has been widely studied in both artificial intelligence and philosophy. Several sophisticated formalizations have been developed to capture its different facets, including forward-looking and backward-looking responsibility, as well as the distinction between anticipating responsibility and attributing it. Existing formal models of responsibility are based on (i) game theory \cite{baier2021game,BrahamHees2012,LoriniMuhlenbernd2018}; (ii) logic, including STIT (“seeing-to-it-that”) logic \cite{LoriniLonginMayor2014,AbarcaBroersen2022,BaltagCanavottoSmets2021,LoriniSchwarzentruber2011}, LTLf (linear temporal logic over finite traces) \cite{ParkerGrandiLorini2023,degiacomo2025responsibility}, Alternating-time Temporal Logic (ATL) \cite{Yazdanpanah2019,BullingDastani2013}, and logics of strategic and extensive games \cite{Shi2024,NaumovTao2021,NaumovTao2023}; and (iii) structural equation models \cite{ChocklerHalpern2004}. Out of these formalizations, logic-based approaches are especially well-suited for the broader goal of verifiably safe AI, since a logical formalization of responsibility allows for formal verification and provable guarantees about when a system is responsible for an outcome. Despite these advances, the learning-theoretic properties of responsibility attribution remain poorly understood.

Our paper aims to address this gap by providing an in-depth theoretical and empirical investigation of the learnability aspects of responsibility notions. Specifically, building on \cite{LoriniLonginMayor2014}, who introduced formal definitions of active and passive responsibility, and on \cite{degiacomo2025responsibility}, who refined the analysis of passive responsibility by distinguishing weak passive from strong passive responsibility, we study the question of whether these notions can be learned from examples.

%Informally, an agent is actively responsible for achieving a given outcome if their strategy was decisive in achieving it, while they are weakly passively responsible for letting the outcome occur if they could have prevented the outcome from occurring, and strongly passively responsible if, additionally, they had no valid excuse for choosing the strategy they have chosen, assuming they wanted the outcome not to occur.

We carry out our analysis within the framework of Boolean games~\cite{Harrenstein2001}, which provides a general setting for representing these notions and embedding them into a vector space, which is used for studying learnability. In a Boolean game, each agent controls a set of propositional variables, and the outcome is determined by whether a (shared) propositional goal formula is satisfied under the agents' joint strategy profile. This framework is expressive enough to capture a wide range of multi-agent scenarios and different types of responsibility involved in them while allowing for formal analysis. 
The three notions of responsibility, namely active, weak passive, and strong passive, formulated in a Boolean game setting differ in their logical complexity and, as we show, in their learnability. Specifically, we examine whether, given a dataset of strategy profiles labeled with responsibility verdicts, a learner can effectively generalize to new profiles. We believe this is an interesting question both practically and theoretically, as in realistic deployments responsibility verdicts may need to be computed at scale, and understanding their learnability may shed light on their underlying computational properties. We hope that a refinement of this process could lead to similar analyses about the learnability of other ethically salient concepts such as fairness, blame, or honesty. Overall success with such an agenda would allow us to predict whether LLMs are capable of acting on and understanding behavioral safety properties we care about, moving the needle towards bringing about verifiably ethical AI.

\paragraph{Main Contributions and Roadmap}

We make the following theoretical contributions. First, we recast existing formal notions of active, weak passive, and strong passive responsibility within the setting of Boolean games, providing a unified logical foundation for all three notions that is amenable to a learnability analysis. Building on this, we define an embedding of Boolean game instances into fixed, one-dimensional
binary vectors, and show that active, weak passive, and strong passive responsibility are
efficiently PAC-learnable under conjunctive propositional goals (Theorem 1), exploiting a local
decomposition structure in which each variable's contribution to responsibility can be assessed
independently. Then, we extend this analysis to CNF goals with partition structure, showing that
active and weak passive responsibility remain PAC-learnable with polynomially many examples
(Theorem 2). Without partition structure, evaluating strong passive responsibility becomes
NP-hard, so that it is not efficiently PAC-learnable unless $\mathrm{NP} \subseteq \mathrm{P/poly}$ (Theorem 3). Finally, when goals are unrestricted propositional formulas that are not part of the input, none of the three notions is PAC-learnable, even for computationally unbounded learners (Theorem 4). On the empirical side, we (i) constructed and trained models of feed-forward architecture in an attempt to demonstrate the learnability of the said notions with feed-forward neural networks. Apart from rather lightweight and simple models, we also (ii) fine-tuned various state-of-the-art LLMs to perform the learning task, reinforcing our findings that the notions of responsibility are, though critical, vastly overlooked in LLMs as the language models demonstrate no higher performance compared to simpler models that are roughly 700,000 times smaller.

To sum up, the overall contribution of the paper lies in 
bringing together theoretical and empirical analyses of the 
learnability of responsibility notions within a unified formal 
framework. While our PAC-learnability analysis characterizes how 
the learnability of these notions depends on their logical 
complexity and the structure of goal formulas, our empirical 
investigation aims to assess whether these theoretical distinctions 
are reflected in practice. The choice of lightweight, task-specific 
neural networks and fine-tuned LLMs is motivated by our aim to 
compare two substantially different learning approaches to the 
same responsibility classification tasks. In particular, our 
objective is not merely to assess whether LLMs can learn notions 
of responsibility, but also to investigate whether considerably 
simpler, task-specific architectures can effectively compete with 
large-scale pretrained models on such tasks.

%The proofs and the source code used for the experiments  are provided in the Supplementary Material.\eminote{This sentence  should be removed. }

%The remainder of this paper is structured as follows: in Implementation, we provide information related to the construction of deterministic model checking algorithms, creation of CNF games, construction of the dataset, and the learning of notions of responsibility in various scenarios.
%We report the evaluation results in Evaluation, followed by Discussions and Perspectives.
%After that, with Conclusion, we wrap the paper up.

\subsection{Related Work}

The formal study of responsibility is not new. The specific notions studied here build on \cite{LoriniLonginMayor2014}, who introduce active and passive responsibility within a
STIT (“seeing-to-it-that”) 
logic-based framework, and on \cite{degiacomo2025responsibility} who refine passive responsibility by distinguishing between weak and strong notions. A related distinction appears in \cite{Shi2024}, who separates counterfactual responsibility from responsibility for seeing-to-it in extensive-form games and shows that the two notions are mutually undefinable. \cite{ChocklerHalpern2004} offer a structural equation-based approach to responsibility and blame, while \cite{BrahamHees2012} develop a game-theoretic account of moral responsibility which bears a similarity to the excuse-based refinement we use in our framework. Our paper complements these prior works by fixing specific definitions of responsibility
in the Boolean game setting 
and studying their learnability, rather than proposing new formalizations. 
% \joelnote{cite analogy paper somewhere here as well?}
% \dn{Done, cited!}

There have also been efforts to specifically gauge the ability of LLMs to assign responsibility. \cite{Xiang2025} and \cite{Bigelow2025} both find that LLMs assign responsibility based on actual rather than counterfactual contributions, thus diverging from human patterns of reasoning in the same prompts. We also assess how well LLMs understand responsibility, but by measuring how hard the different notions are for them to learn, rather than how they would apply these notions when attributing responsibility. 

For the learnability of responsibility perhaps the most relevant work done is \cite{Hammond2021}, which examines how to learn a tractable probabilistic model of a domain from data, enabling an existing formal notion of responsibility and blame 
based on \cite{HalpernKleimanWeiner2018}
to be computed efficiently. By contrast, we investigate whether responsibility notions themselves  can be learned directly from labeled examples. We provide a PAC learning analysis of three formal notions of responsibility in Boolean games, identifying the logical conditions under which they are learnable. We further validate our theoretical findings by comparing lightweight neural networks and large language models on a responsibility prediction task. To our knowledge, we are the first to provide such a PAC learnability analysis of responsibility.

% study the learning of responsibility and blame via constrained probabilistic models. Similar to the findings of the present work, they find that restrictions on the learning problem are necessary for tractability of learning, only the way by which they enforce these restrictions (via probabilistic constraints) differ from ours. 

% Our present investigation adds to this existing work by examining the learnability of multiple notions of responsibility. 
Other works gauging the learnability of desirable ethical notions other than responsibility include \cite{Cousins2021}, where structural restrictions on the problem bear on the learnability of fairness. 
Furthermore, although concerned neither with the learnability of 
responsibility nor with fine-tuned LLMs, \cite{Nicolau2025} 
investigate the learnability of CNF formulas by neural networks, 
in a manner similar to our investigation of the learnability of 
responsibility notions defined in terms of CNF goals. 
Their finding that neural networks generalize well on Boolean 
functions is consistent with our results for lightweight, 
task-specific neural networks. 
% , except that they are concerned with learning formula satisfiability rather than  responsibility notions expressed in a logical setting. 
% Adopting a similar approach to binary feature representations, \cite{Afantenos2026} \elnote{Revise  reference in the bib file} show strong consistency between theoretical proofs of learnability 
% of notions of proportional analogy 
% and empirical results from neural models and LLMs, though on a different domain.
% Our work extends all this in that we provide a PAC learnability analysis of multiple responsibility notions, gauging the learnability of these notions across different types of CNF goal formulas at the same time.

More work has been done on the evaluation of LLMs on moral and ethical reasoning tasks more generally. \cite{Hendrycks2021} introduce the ETHICS benchmark, a dataset of scenarios requiring moral judgments about concepts such as justice, duties and virtues, finding that even large models fall well short of human performance across all these categories. \cite{Emelin2021} examine a related but distinct capability, seeing whether language models can produce descriptions that satisfy predefined goals under normative constraints and anticipate the consequences of norm violations, finding that models struggle to generalize reliably to novel situations requiring normative judgment. Meanwhile, \cite{Jin2022} probe whether LLMs track human moral judgments across situations involving exceptions, while \cite{Almeida2024} study legal and moral reasoning in LLMs more broadly and observe consistent differences from human judgment. In a similar vein, \cite{Sachdeva2025} find that LLMs make systematically different judgments from humans on everyday moral dilemmas, while \cite{Samway2025} show that this divergence extends to reasoning strategy, with LLMs preferring consequentialist reasoning even in scenarios where humans apply deontological principles. Overall, our work differs from these studies in that, rather than evaluating LLMs on specific moral reasoning tasks, we study the fundamental question of whether formal notions of responsibility, a cornerstone of ethical reasoning, are learnable from labeled examples. Our comparison with LLMs complements this theoretical analysis by empirically evaluating the extent to which fine-tuned LLMs can learn responsibility judgments from labeled examples. 

\section{Background}

We begin by defining the key concepts used throughout this paper: Boolean games with a common goal, notions of responsibility, and the PAC model of learnability.

\subsection{Boolean Games}

We assume a non-empty finite
set of agents $\mathbb{AGT}=
\{1,\ldots, m\}$. 
In the general definition of a Boolean game, each agent is assumed to have a goal represented by a propositional formula. Here, we consider Boolean games with a common goal, where all agents pursue it. 

\begin{definition}[Boolean game with common   goal]\label{def: boolgame}
A Boolean game with common goal 
is a  tuple
 $\Gamma= \big(\mathbb{P} ,  \Phi_1, \ldots , \Phi_m, \gamma  \big)$
where: 
\begin{itemize}
    \item $\mathbb{P}$ is
a finite set of Boolean variables; 

\item $\Phi_1, \ldots , \Phi_m$ is
a partition of 
$\mathbb{P} $,
with $\Phi_i$
the set of Boolean variables
controlled by agent $i$; 

\item  
 
 $\gamma $ is a  propositional formula built
 from $\mathbb{P}$
 representing the goal shared by the agents.

\end{itemize}
\end{definition}

The set of \emph{strategies} for agent $i$ in the Boolean game with common goal   $\Gamma $ is 
$\mathit{St}_{i}^\Gamma = 2^{\Phi_i}$
with elements denoted
$X_i, X'_i, \ldots$
Given a coalition  $\group  \in 2^{\mathbb{AGT}} $,
we define $\Phi_{\group}= \bigcup_{i \in \group } \Phi_i $.
The set of strategy profiles for $\group$ is
$\mathit{St}_{\group}^\Gamma = 2^{\Phi_\group}$. 
(Note that $\Phi_{\mathbb{AGT}}=\mathbb{P}$.)
Elements of $\mathit{St}_{\group}^\Gamma$ are denoted $X_\group, X'_\group, \ldots$.
For simplicity, given
an agent $i\in \mathbb{AGT}$, we write
$-i$
instead of $\mathbb{AGT}\setminus\{i\}$.
Moreover, we write 
$\mathit{St}^\Gamma$ instead of $\mathit{St}_{\mathbb{AGT}}^\Gamma$ and, when the context is clear,
we denote its elements by $X,X', \ldots$.

The  satisfaction relation
$\models$
between a valuation/strategy $X \subseteq\mathbb{P} $ 
and a propositional formula $\gamma$
is defined inductively in the usual way,  as follows: $ X \models p  \text{ iff }
    p \in X$; $   X \models \neg \gamma  \text{ iff }
  X \not \models \gamma $;
  $  X \models  \gamma_1 \wedge \gamma_2 \text{ iff }
  X   \models \gamma_1 \text{ and }  X   \models \gamma_2 $.

% \begin{eqnarray*}
%        V \models p & \text{ iff }&
%     p \in V,\\
%         V \models \neg \gamma & \text{ iff }&
%   V \not \models \gamma ,\\
%           V \models  \gamma_1 \wedge \gamma_2 & \text{ iff }&
%   V   \models \gamma_1 \text{ and }  V   \models \gamma_2  .
% \end{eqnarray*} 

% As usual,
% this can be defined using $\max$
% and $\min $
% operations.
% We define 
% \begin{align*}
%     f_V : \mathcal{L}_{\mathsf{PROP}} (\mathbb{P})  \longrightarrow  \{0,1 \}
% \end{align*}
% with 
% \begin{align*}
%     f_V(p)=1 & \text{ iff }
%    p \in V,\\
%        f_V(\neg \gamma )=1 & \text{ iff }
% 1-f_V(\gamma)=0,\\
%        f_V( \gamma_1 \wedge \gamma_2 )=1 & \text{ iff }
% \min (
% f_V( \gamma_1   ),
% f_V(   \gamma_2 )
%  ) =1 ,\\
%        f_V( \gamma_1 \vee  \gamma_2 )=1 & \text{ iff }
% \max(
% f_V( \gamma_1   ),
% f_V(   \gamma_2 )
% ) =1 .
% \end{align*} 

 \subsection{Responsibility Notions }
We now define three notions of responsibility whose learnability will be studied, adapted from \cite{LoriniLonginMayor2014,degiacomo2025responsibility}. These notions are defined with respect to a Boolean game with a common goal. They capture an agent's responsibility for the failure to achieve the common goal. In this sense, they correspond to a form of blameworthiness, as blameworthiness is understood here as responsibility for a collectively undesirable outcome.

The first notion we consider is active responsibility,
as defined in \cite{LoriniLonginMayor2014}: an agent's responsibility for ensuring that the common goal is not achieved, assuming that the failure to achieve the goal was avoidable. It corresponds to the notion of deliberative
STIT
(“seeing-to-it-that”)
from STIT theory 
\cite{BelnapPerloffXu2001}.

\begin{definition}[Active responsibility]
Let $\Gamma= \big(\mathbb{P} ,  \Phi_1, \ldots , \Phi_m, \gamma  \big)$ be a Boolean game with common goal and 
$X \in \mathit{St}^\Gamma $
a strategy profile
in this game.
Agent $i$
is said to be actively responsible 
at $X$
for 
the failure 
to achieve  the common goal
if
   %\begin{align*}
   %    \forall X_{-i}'  \in 
   %    \mathit{St}_{-i }^\Gamma,
%(       X\cap \Phi_i ) \cup
 %      X_{-i}' \models\neg   \gamma . 
 %  \end{align*}
   \begin{align*}
     i) \  \forall X_{-i}'  \in 
       \mathit{St}_{-i }^\Gamma,
(       X\cap \Phi_i ) \cup
       X_{-i}' \models\neg   \gamma ,
    \\
     \text{ and }     ii) \ 
     \exists X'\subseteq \mathbb{P}
     \text{ such that }
     X'\models \gamma. 
   \end{align*} 
   \label{def:active}

\end{definition}
Note that if
$i$
is actively responsible
at $X$,
then
$X \models \neg \gamma$,
which means that agent $i$'s active responsibility
for the failure to achieve the common goal
implies that the common goal
is \emph{actually}
not achieved.

\noindent The following example illustrates active responsibility:

\begin{example}
    Two vehicles, controlled by drivers 1 and 2, are approaching a pedestrian. Each driver controls a Boolean variable representing whether their vehicle hits the pedestrian, $v_1$ and $v_2$, with $\Phi_1 = \{v_1\}$, $\Phi_2 = \{v_2\}$ and $\mathbb{P} = \{v_1, v_2\}$. Setting a variable to true means the corresponding vehicle hits the pedestrian, while setting it to false  means it does not. The shared goal $\gamma = \neg v_1 \land \neg v_2$ is for neither vehicle to hit the pedestrian. In the case where $X = \{v_1, \neg v_2\}$, with driver 1 hitting the pedestrian while driver 2 does not, driver 1 is actively responsible at $X$, as $v_1$ being true alone falsifies $\gamma$, while no choice by driver 2 could have changed the outcome. 
\end{example}

The next definition 
is that of weak passive responsibility,
as defined in \cite{LoriniLonginMayor2014,LoriniSchwarzentruber2011}.
It captures the 
counterfactual
principle of alternative
possibilities
from \cite{Frankfurt1969},
namely, the fact that for an agent to be responsible
for the failure to achieve the common goal
the agent could have prevented the failure. 
\begin{definition}[Weak passive responsibility]
Let $\Gamma= \big(\mathbb{P} ,  \Phi_1, \ldots , \Phi_m, \gamma  \big)$ be a Boolean game with common goal and 
$X \in \mathit{St}^\Gamma $
a strategy profile
in this game. 
   Agent $i$
   is said to be weakly  passively  responsible 
   at $X$
      for 
   the failure 
   to achieve  the common goal 
   if
   \begin{align*}
   X \models \neg \gamma  \text{ and }
       \exists  X_{i}'  \in 
       \mathit{St}_{i }^\Gamma \text{ such that }
(       X\cap \Phi_{-i } ) \cup
       X_{i}' \models \gamma . 
   \end{align*}
   \label{def:weakpassive}
\end{definition}

The following example illustrates weak passive responsibility:

\begin{example}
    Two agents, 1 and 2, tend a shared plant, and either may water it, with $w_1$ and $w_2$ respectively capturing this fact. The common goal is the survival of the plant, which happens iff exactly one agent waters it (both under- and overwatering the plant could kill it), expressed as $\gamma = (w_1 \vee w_2) \land (\neg w_1 \vee \neg w_2)$. In the case where $X = \{\neg w_1, \neg w_2\}$, both agents are weakly passively responsible at $X$, as each agent could have unilaterally made $\gamma$ true by watering the plant. 
\end{example}
 
The third notion we define is that of strong passive responsibility, adapted from \cite{degiacomo2025responsibility}. It strengthens the notion of weak passive responsibility by adding the requirement that the responsible agent had no excuse for choosing the strategy they selected. The notion of excuse is based on weak dominance, namely the idea that, for an agent to have an excuse for a given choice, there must be no alternative choice available to the agent that weakly dominates the one actually selected. This notion of excuse is closely related to the notion of \emph{avoidance potential},  discussed in \cite{BrahamHees2012}.

\begin{definition}[Excuse]
Let $\Gamma = \big(\mathbb{P}, \Phi_1, \ldots, \Phi_m, \gamma\big)$ be a Boolean game with common goal
and $X_i \in \mathit{St}_{i}^\Gamma$ a strategy for agent $i$. Agent $i$ has an excuse to play $X_i$ if
\begin{align*}
  \not\exists X_i' \in \mathit{St}_{i}^\Gamma \text{ such that } X_i' \text{ weakly dominates } X_i,
\end{align*}
where $X_i'$ weakly dominates $X_i$ if
\begin{align*}
  &i)\ \exists X_{-i}'' \in \mathit{St}_{-i}^\Gamma \text{ such that } X_i' \cup X_{-i}'' \models \gamma\\
  &\phantom{i)\ } \text{and } X_i \cup X_{-i}'' \models \neg\gamma, \text{ and}\\
  &ii)\ \forall X_{-i}'' \in \mathit{St}_{-i}^\Gamma, \text{ if } X_i \cup X_{-i}'' \models \gamma\\
  &\phantom{ii)\ } \text{then } X_i' \cup X_{-i}'' \models \gamma.
\end{align*}
\end{definition}

% \begin{definition}[Excuse based on strong dominance]
% Let $\Gamma= \big(\mathbb{P} ,  \Phi_1, \ldots , \Phi_n, \gamma  \big)$ be a Boolean game with common goal and 
% $X_i \in \mathit{St}_{i}^\Gamma$
% a strategy for agent $i$.  
% Agent $i$
% has a
% (strong dominance- based)
% excuse to play $X_i$
% if 
%    \begin{align*}
%   \not \exists X_i' \in 
%       \mathit{St}_{i }^\Gamma \text{ such that  }
%       X_i' \text{ strongly dominates }X_i, 
%    \end{align*}
%    where 
%    $ X_i' \text{ strongly dominates }X_i$
%    if 
%     \begin{align*} \forall 
% X_{-i}'' \in 
% \mathit{St}_{-i }^\Gamma,
% X_i \cup X_{-i}'' \models \neg \gamma
% \text{ and  }
% X_i' \cup X_{-i}'' \models \gamma. 
%    \end{align*}
% \end{definition}

\begin{definition}[Strong  passive responsibility]\label{def:strongpassive}
Let $\Gamma= \big(\mathbb{P} ,  \Phi_1, \ldots , \Phi_m, \gamma  \big)$ be a Boolean game with common goal and 
$X \in \mathit{St}^\Gamma $
a strategy profile
in this game. 
   Agent $i$
   is said to be strongly  passively  responsible 
   at $X$
      for 
   the failure 
   to achieve  the common goal 
   if $i$ is weakly passively  responsible at
   $X$ for that failure 
   and, moreover, $i$
   has no   excuse for playing  $X_i$. 
\end{definition}

The following example illustrates strong passive responsibility. 

\begin{example}
\label{ex:plant_tending}
    In a variation of the previous example, three agents 1, 2, and 3 tend a shared plant. Agent 1 controls $p_1$ (tap water), agent 2 controls $p_2$ (rainwater), and agent 3 controls $p_3$ (fertilizer). The common goal of the plant thriving is realized iff at least one water source is used and fertilizer is applied, so $\gamma = (p_1 \vee p_2) \land p_3$.  
    In the case where $X = \{\neg p_1, \neg p_2, p_3\}$, both agents 1 and 2 are strongly passively responsible, as agent 1 choosing $p_1$ weakly dominates choosing  $\neg p_1$ since it would have been sufficient for realizing $\gamma$, so agent 1 cannot appeal to an excuse for their inaction. Parallel reasoning applies for agent 2's strong passive responsibility.
\end{example}

We will be examining the learnability of responsibility when the goal $\gamma$ takes two different forms: conjunctive propositional (CP) formulas  and general-case CNF formulas. That is, we look at the case where $\gamma$ is of form $
    p_1 \land  \dots \land p_n$
where $p_i$ is a literal atom, and of form $
    (p_{1,1} \vee \cdots \vee p_{1,n_1}) \wedge \cdots \wedge (p_{k,1} \vee \cdots \vee p_{k,n_k})$, 
where each $p_{i, j}$ is a literal atom. We denote by $C_\ell$ as the $\ell$th clause, a disjunction of $n_\ell$ literals. 

%We may furthermore divide CNF formulas into \textit{partitioned} \textit{non-partitioned} ones, general ones, where a CNF formula is partitioned if each variable appears at most in one clause, and non-partitioned otherwise. 

The motivation for using propositional conjunctions comes down to the ease of embedding, with CNFs being an intuitive next step forward from pure conjunctions for formulas that also contain disjunctions. Furthermore, under CP goals, weak passive and strong passive responsibility coincide, whereas with non-partitioned CNF formulas, they do not. We also present a negative result for general propositional formulas.

\subsection*{PAC Learnability}

PAC (probably approximately correct) learnability is a commonly known model for formal learning,
allowing one to bound the number of examples sufficient to reach a given error on unseen data with a given probability, both fixed beforehand. As every class of functions on a fixed finite domain is trivially learnable, we consider families of classes indexed by a size parameter $n$, with instance spaces $\mathcal{X}_n = \{0,1\}^{d(n)}$ for a polynomial $d$. Throughout, $n$ is the number of variables in the game. Since the sets $\Phi_1, \ldots, \Phi_m$ partition $\mathbb{P}$, the number of agents $m$ is at most $n$, so bounds polynomial in $n$ and $m$ are polynomial in $n$. A \emph{concept class family} is then $\mathcal{C} = (\mathcal{C}_n)_{n \in \mathbb{N}}$ with $\mathcal{C}_n \subseteq \{c : \mathcal{X}_n \to \{0,1\}\}$. For a distribution $D$ over $\mathcal{X}_n$, a target $c \in \mathcal{C}_n$ and a hypothesis $h : \mathcal{X}_n \to \{0,1\}$, we write $\mathrm{err}_{D}(h) := \Pr_{x \sim D}[h(x) \neq c(x)]$.

\begin{definition}[PAC learnability]\label{def:pac}
$\mathcal{C}$ is \emph{PAC-learnable} if there exist an algorithm $A$ and a polynomial $p$ such that
for every $n$, every $c \in \mathcal{C}_n$, every distribution $D$ over $\mathcal{X}_n$, and all
$\varepsilon, \delta \in (0,1)$: given $N \geq p(n, 1/\varepsilon, 1/\delta)$ i.i.d.\ examples
$(x, c(x))$ with $x \sim D$, $A$ outputs a hypothesis $h$ with
$\Pr[\mathrm{err}_D(h) \leq \varepsilon] \geq 1 - \delta$. It is \emph{PAC-learnable by}
$\mathcal{H} = (\mathcal{H}_n)$ if moreover $h \in \mathcal{H}_n$, and \emph{efficiently}
PAC-learnable if, in addition, $A$ runs in time polynomial in $n$, $1/\varepsilon$, $1/\delta$ and
outputs $h$ as a representation evaluable in time polynomial in $n$.
\end{definition}

\section{Embedding and Learnability Results}
\label{sec:embeddings}

We now introduce the embeddings used to transform a given Boolean game with common goal into a vectorized form, which is employed for the learning task. We clarify that the task is, in the general case, to learn a classifier function $f_{verif} : \mathit{St}^\Gamma \times
\mathbb{AGT}  \rightarrow \{0,1\}$
taking, from a single-goal Boolean game, a strategy profile $X$ and a player in the game whose responsibility we want to gauge for the formula resulting from playing $X$, and outputting a judgment (1 for yes, 0 for no) of whether or not the agent is responsible for this outcome based on $X$ being played. To do this, we define an embedding from $St^\Gamma \times \mathbb{AGT}$ to a 1-dimensional vector. Embeddings for the CP formulas and CNF formulas are slightly different, and we begin by presenting the embedding for the former. 

Specifically, we represent the CP embedding as a function $f_{CP} : \mathit{St}^\Gamma \times
\mathbb{AGT}  \rightarrow \{0, 1\}^{d_1}$, where $d_1 = n(m+3) + m$ with $n$ being the number of variables in the game and $m$ the number of players in the game. That is, $f_{CP}$ maps the same input as $f_{verif}$ to a row vector capturing all of the relevant information from the Boolean game, as follows: 

\begin{align*}
    f_{CP}(X, i) := \textbf{G} || \sigma || \Pi || \textbf{i}
\end{align*}

where $||$ represents vector concatenation and where each of the four components is:

\begin{equation*}
    \textbf{G} = (\alpha(1), \dots, \alpha(n), \beta(1), \dots, \beta(n)) \in \{0, 1\}^{2n}
\end{equation*}

where $\alpha(j) = 1$ iff variable $p_j$ appears positively in $\gamma$, and $\beta(j) = 1$ iff $p_j$ appears negatively in $\gamma$, and

\begin{equation*}
    \sigma = (X(p_1), \dots, X(p_n)) \in \{0, 1\}^n
\end{equation*}

where $X(p_j)$ represents the actual value of $p_j$ under strategy $X$, and

\begin{equation*}
    \Pi = \pi_1 \| \pi_2 \| \cdots \| \pi_m \in \{0, 1\}^{mn}
\end{equation*}

where each $\pi_i \in \{0,1\}^n$ is an indicator vector with $(\pi_i)_j = 1$ iff agent $i$ controls variable $p_j$. Finally, we have: 

\begin{equation*}
    \textbf{i} \in \{0, 1\}^m
\end{equation*}

where the entry for the queried agent $i$ is 1 and all others are 0. 

We now introduce a modified embedding for CNF formulas. Similar to the CP case, we represent the CNF embedding as a function $f_{CNF} : \mathit{St}^\Gamma \times
\mathbb{AGT}  \rightarrow \{0, 1\}^{d_2}$, where $d_2 = 2n^2 + n(m+1) + m$ with $n$ being the number of variables in the game and $m$ the number of players in the game. $f_{CNF}$ maps the same input as into $f_{verif}$ to a row vector capturing all of the relevant information from the Boolean game in the following way:

\begin{align*}
  f_{CNF}(X, i) := V \,\|\, \sigma \,\|\, \Pi \,\|\, i
\end{align*}

where $V = V_1 \| \cdots \| V_n \in \{0,1\}^{2n^2}$ consists of one block per clause slot, with
$V_\ell = V^+_\ell \| V^-_\ell \in \{0,1\}^{2n}$. Here $(V^+_\ell)_j = 1$ iff $p_j$ occurs positively in
the $\ell$-th clause, and $(V^-_\ell)_j = 1$ iff $p_j$ occurs negatively in it. Goals may have at most $n$
clauses, and unused clause slots are just filled with zeros. This records each occurrence of a variable
together with its sign, so that distinct CNF goals yield distinct embeddings. The components
$\sigma$, $\Pi$ and $i$ are as in the CP embedding.
We use these embeddings for examining the learnability of each type of responsibility. Specifically, we examine the learnability of
\begin{align*}
      f_{\tau } : \mathit{St}^\Gamma \times
\mathbb{AGT}  \rightarrow \{0, 1\}
\text{ with }\tau \in \{a,w,s\} 
\end{align*}

% \begin{equation}
%     f_{a} = \{S, a\} \rightarrow \{0, 1\}
% \end{equation}

% \begin{equation}
%     f_{w} = \{S, a\} \rightarrow \{0, 1\}
% \end{equation}

% \begin{equation}
%     f_{s} = \{S, a\} \rightarrow \{0, 1\}
% \end{equation}

where the input is transformed into a $d_1$ digit or $d_2$ digit binary vector via $f_{CP}$ or $f_{CNF}$, which is then mapped to 0 or 1 depending on whether the player bears that specific type of responsibility for an outcome (with $f_a$ gauging active, $f_w$ gauging weak passive, and $f_s$ gauging strong passive responsibility). Thus, strictly speaking the function whose learnability we are gauging is:

\begin{align*}
    f_\tau : \{0, 1\}^{d_x} \rightarrow \{0, 1\}
\end{align*}

 where $d_x$ refers to either $d_1$ or $d_2$. 

\begin{example}
We use the plant-watering scenario from before to illustrate the embedding in action, with the
goal $\gamma = (p_1 \vee p_2) \wedge p_3$, and consider the same case where
$X = \{\neg p_1, \neg p_2, p_3\}$. With $C_1 = (p_1 \vee p_2)$ and $C_2 = p_3$, we note that under
$X$, $C_1$ is falsified and thus $X \models \neg\gamma$. Table~\ref{tab:embedding-example} shows
$f_{CNF}(X, 1)$ for queried agent~1.
\end{example}
 
We now introduce our first result, which concerns the learnability of the different notions of
responsibility with conjunctive goals. Under such goals, each notion decomposes into local rules on
the per-variable features $x_j = (\alpha(j), \beta(j), X(p_j), [\pi(p_j) = i]) \in \{0,1\}^4$,
combined by a fixed $\bigvee / \bigwedge$ shape. We call the class of all functions of this shape,
with local rules ranging over all maps $\{0,1\}^4 \to \{0,1\}$, a \emph{template class}
$\mathcal{T}^\tau$ (see the proof for the exact shapes). The learner is thus not told which local
rules define the target notion, and must identify them from labeled examples.

\begin{theorem}\label{thm:cp}
With conjunctive goals, $f_a$, $f_w$ and $f_s$ are efficiently PAC-learnable, as members of the
template classes $\mathcal{T}^\tau$.
\end{theorem}

Theorem~\ref{thm:cp} extends to CNF goals whose clauses share no variables. For such
\emph{partitioned} goals, the same local rules apply within each clause, with the clause grouping read
from $V^+, V^-$.

\begin{theorem}\label{thm:partitioned}
With CNF goals, $f_a$, $f_w$ and $f_s$ are members of the class of all Boolean functions on
$\{0,1\}^{d_2(n)}$, which is learnable for each fixed $n$ with sample complexity exponential in $n$.
With partitioned CNF goals, $f_a$ and $f_w$ are PAC-learnable, as members of the template classes
$\mathcal{T}^\tau$, with sample complexity polynomial in $n$.
\end{theorem}

Without partition structure, this local decomposition fails, since whether an agent can achieve the goal
requires a joint search over variables shared between clauses. Here the goal is part of the input,
so the target is a single known function and examples are not the obstacle. Rather, the difficulty lies with computation, as evaluating $f_s$ is NP-hard for CNF goals and thus rules out efficient learning under a
standard complexity assumption.

\begin{theorem}\label{thm:cnf-hard}
With non-partitioned CNF goals, if $\{f_s\}$, or any family containing it, is efficiently
PAC-learnable, then $\mathrm{NP} \subseteq \mathrm{P/poly}$.
\end{theorem}

Finally, goals of unrestricted size cannot be embedded at polynomial size. The goal is then not part
of the input, and learning responsibility amounts to identifying the goal from labeled profiles. This
obstacle is statistical rather than computational.

\begin{theorem}\label{thm:unrestricted}
With general propositional goals, not part of the input, $\mathcal{C}^\tau_n = \{X \mapsto
f_\tau(\gamma, X, i) \mid \gamma \text{ satisfiable}\}$ has VC dimension $2^n - 1$ for
$\tau \in \{a, w, s\}$, so the family $\mathcal{C}^\tau = (\mathcal{C}^\tau_n)$ is not PAC-learnable, even with arbitrary hypotheses and unbounded computation.
\end{theorem}

\begin{table*}[t]
\centering
\small
\setlength{\tabcolsep}{6pt}
\begin{tabular}{@{}lll@{}}
\toprule
\textbf{Component} & \textbf{Description} & \textbf{Value} \\
\midrule
$V$ & $V_1$: $p_1, p_2$ positive in $C_1$; $V_2$: $p_3$ positive in $C_2$; $V_3$ is padding
    & $[\underbrace{1,1,0}_{V^+_1},\underbrace{0,0,0}_{V^-_1},~
        \underbrace{0,0,1}_{V^+_2},\underbrace{0,0,0}_{V^-_2},~
        \underbrace{0,0,0}_{V^+_3},\underbrace{0,0,0}_{V^-_3}]$ \\
$\sigma$ & $X(p_1){=}0$, $X(p_2){=}0$, $X(p_3){=}1$
    & $[0,0,1]$ \\
$\Pi$ & $\pi_1{=}[1,0,0]$, $\pi_2{=}[0,1,0]$, $\pi_3{=}[0,0,1]$
    & $[1,0,0,~0,1,0,~0,0,1]$ \\
$\textbf{i}$ & One-hot vector for agent 1
    & $[1,0,0]$ \\
\bottomrule
\end{tabular}
\caption{Embedding components for Example 4.}
\label{tab:embedding-example}
\end{table*}

\section{Experimental Setting}
\label{sec:implementation}

% \subsection{Verifiers}

% The algorithm for active responsibility verification checks if the current agent's action enforces an outcome, plus if an alternative action of the queried agent alongside an environment change could have changed the outcome--as in Definition~\ref{def:active}.
% That for weak-passive responsibility following Definition~\ref{def:weakpassive} checks if there exists any alternative action of the agent that could have changed the negative outcome, and the algorithm for strong-passive responsibility per Definition~\ref{def:strongpassive} tops it up with checking whether the alternative action dominates the current one.

\subsection{Games and Dataset}
For experiments, we implement plant tending games similar to Example~\ref{ex:plant_tending}.
We generate Boolean normal-form games utilising a randomly sampled CNF representation over $n_\mathtt{agt} \in \{3, 4, 5\}$ agents. 
Rather than an exhaustive enumeration of the $2^{2^{n_\mathtt{agt}}}$ possible games---which becomes computationally intractable as $n_\mathtt{agt}$ increases---we employ independent and identically distributed (i.i.d.) random sampling to construct our datasets, aligning with the assumptions of PAC learning. 
Because random Boolean formulas evaluate to 0--negative with significantly higher probability than 1--positive, naive sampling yields heavily imbalanced labels. 
To prevent the networks from collapsing into majority-class prediction, we implement rejection sampling to enforce a perfectly balanced dataset, guaranteeing an equal distribution of positive and negative labels for each of the three notions of responsibility (active, weak passive, and strong passive) across all agent counts.
We automatically obtain the instance's label using the corresponding notion-dependent verifier.
On each dataset, we apply the 80--10--10 segmentation strategy to obtain the train--dev--test subsets for training, validation, and evaluation.

We implement  three model checking algorithms, hereafter termed \textit{verifiers}, to automatically verify the active, weak and strong passive responsibility of a target agent
in line with Definitions~\ref{def:active},~\ref{def:weakpassive} and~\ref{def:strongpassive}.

\subsection{Learning with Neural Networks}
We attempt to learn the notions of responsibility with models of artificial neural network (ANN) architecture.
The models are trained on the generated datasets of various scales, depending on the number of agents involved.

\begin{figure}[bht]
    \centering
    \resizebox{0.89\linewidth}{!}{%
    \begin{tikzpicture}[
        node distance=0.5cm and 0.8cm,
        % Box styles adapted for left-right orientation
        box/.style={rectangle, rounded corners=3pt, minimum width=1.6cm, minimum height=3.2cm, align=center, font=\sffamily, thick},
        encoder/.style={box, fill=cyan!15, draw=cyan!60!blue, minimum height=4.8cm},
        dense/.style={box, fill=orange!20, draw=orange!60!black},
        dropout/.style={box, fill=green!20, draw=green!60!black},
        decoder/.style={box, fill=yellow!20, draw=yellow!50!orange, minimum height=4.8cm},
        % Plus node style
        plus/.style={circle, draw=black, thick, fill=white, text=black, inner sep=1pt, minimum size=0.5cm, font=\bfseries\large},
        % Arrow styles
        arrblack/.style={-{Stealth[scale=1]}, thick, draw=black!80},
        arrblue/.style={-{Stealth[scale=1]}, thick, draw=cyan!60!blue},
        arrorange/.style={-{Stealth[scale=1]}, thick, draw=orange!80!black},
        arrorangedashed/.style={arrorange, dashed},
        % Bounding box styles
        groupbox/.style={draw=black!70, rounded corners=12pt, thick, inner sep=8pt},
        dottedbox/.style={draw=black!60, densely dotted, thick, rounded corners=8pt, inner sep=8pt}
    ]

    % 1. Encoder (Text rotated for vertical pillar look)
    \node[encoder] (encoder) {\rotatebox{90}{Encoder}};

    % 2. Inputs (Placed LEFT of the encoder)
    \node[left=0.6cm of encoder.west, yshift=2cm]  (in_a) {$V$};
    \node[left=0.6cm of encoder.west, yshift=1cm]  (in_b) {$\sigma$};
    \node[left=0.6cm of encoder.west, yshift=0cm] (in_c) {$\Pi$};
    \node[left=0.6cm of encoder.west, yshift=-1cm] (in_d) {$i$};
    \node[left=0.6cm of encoder.west, yshift=-2cm] (in_e) {$t_j$};

    % Arrows pointing RIGHT to the encoder
    \draw[arrblack] (in_a) -- (in_a -| encoder.west);
    \draw[arrblack] (in_b) -- (in_b -| encoder.west);
    \draw[arrblack] (in_c) -- (in_c -| encoder.west);
    \draw[arrblack] (in_d) -- (in_d -| encoder.west);
    \draw[arrblack] (in_e) -- (in_e -| encoder.west);

    % 3. Plus Operator (Placed RIGHT of the encoder)
    \node[plus, right=0.6cm of encoder] (plus) {$+$};

    % Blue arrows from Encoder RIGHT to Plus
    \draw[arrblue] ([yshift=2cm]encoder.east) .. controls +(0.6,0) and +(0,0.6) .. (plus.north);
    \draw[arrblue] ([yshift=1cm]encoder.east) .. controls +(0.4,0) and +(-0.5,0) .. ([yshift=0.15cm]plus.west);
    \draw[arrblue] ([yshift=0.0cm]encoder.east) .. controls +(0.0,0) and +(-0.5,0) .. (plus.west);
    \draw[arrblue] ([yshift=-1cm]encoder.east) .. controls +(0.4,0) and +(-0.5,0) .. ([yshift=-0.15cm]plus.west);
    \draw[arrblue] ([yshift=-2cm]encoder.east) .. controls +(0.6,0) and +(0,-0.6) .. (plus.south);

    % 4. Model Inner Components (Flowing RIGHT)
    \node[dense, right=0.7cm of plus] (dense1) {\rotatebox{90}{Dense}};
    \node[dropout, right=0.5cm of dense1] (dropout) {\rotatebox{90}{Dropout + Activ.}};
    \node[dense, right=0.7cm of dropout] (dense2) {\rotatebox{90}{Dense}};

    % Connections inside the model (Flowing RIGHT)
    \draw[arrblue] (plus.east) -- (dense1.west);
    \draw[arrorange] (dense1.east) -- (dropout.west);
    \draw[arrorange] (dropout.east) -- (dense2.west);

    % 5. Dotted Sub-groups
    % Intermediate Block
    \node[dottedbox, fit=(dense1) (dropout)] (int_block) {};
    \node[anchor=south, font=\sffamily\scriptsize\color{black!60}] (int_label) at ([yshift=-0.08cm]int_block.south) {Intermediate block};
    
    % Final Block
    \node[dottedbox, fit=(dense2)] (fin_block) {};
    \node[anchor=south, font=\sffamily\scriptsize\color{black!60}] (fin_label) at ([yshift=-0.08cm]fin_block.south) {Final block};

    % 6. "*n" Multiplier Label
    \node[anchor=south, font=\sffamily\small\bfseries, text=black!80] at ([yshift=-0.02cm]int_block.north) {$*n$};

    % 7. Model Main Group Box
    \node[groupbox, fit=(int_block) (fin_block) (int_label) (fin_label)] (ff_model) {};
    \node[anchor=south, font=\sffamily\color{black!80}] at ([yshift=0.15cm]ff_model.north) {Feedforward Model};

    \end{tikzpicture}
    }
    \caption{Architecture of our lightweight model}
    \label{fig:ff-model_arch}
\end{figure}
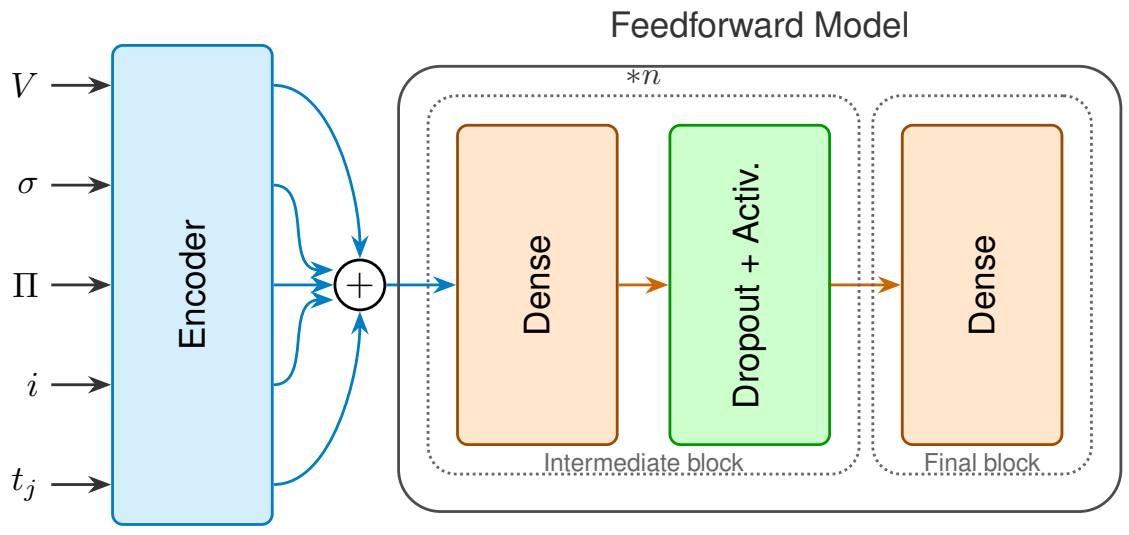

We build lightweight models of feed-forward neural architecture.
Each model consists of multiple intermediate blocks of dense and dropout-activation layers, followed by a final dense layer for binary classification.
The model takes as input the concatenated embeddings $V \,\|\, \sigma \,\|\, \Pi \,\|\, \textbf{i} \,\|\, t_j$ and returns 1 if the queried agent $i$
% \elnote{Problem with notation. It should be $i$. } 
is responsible by the queried responsibility type $t_j$, or 0 otherwise.
The architecture of the model is illustrated in Figure~\ref{fig:ff-model_arch}. 

\noindent We group our learning goals into three scenarios:
\begin{itemize}
    \item[1.] Separate models for each notion of responsibility, and
    \item[2.] Separate models for active and passive responsibility, and
    \item[3.] Unified model for all notions of responsibility
\end{itemize}
Regarding the first scenario, we train three separate models $\mathcal{M}_a,\mathcal{M}_w, \text{ and } \mathcal{M}_s$ for active, weak passive, and strong passive responsibility, respectively. 
We train an additional model $\mathcal{M}_{ws}$ for the passive notions of responsibility designated for the second scenario, and lastly the unified model $\mathcal{M}_{aws}$ for comprehensively learning all the notions.
Training converges gradually for most models, albeit with different hyperparameter configurations regarding the learning rate and number of intermediate blocks. 
We determine these configurations through a hyperparameter grid search and report the scores of the best-performing models. 
The optimal hyperparameters are saved to guarantee reproducibility. 

\subsection{Learning with Large Language Models}
We select several strong open-source models based on their performance on the MTEB text embedding leaderboard~\citep{muennighoff2023mteb} and fine-tune them for sequence classification on our responsibility benchmark.
Concretely, we consider representative models from the \texttt{Qwen}, \texttt{Mistral}, and \texttt{Octen} families as presented in Table~\ref{tab:eval_llm}.
To reduce memory usage and enable fair comparison across model sizes, we employ QLoRA~\citep{dettmers2023qlora} with 4-bit NF4 quantisation for all LLMs.
All models are fine-tuned using the same training hyperparameters, and we use the same train/validation/test partitions and sampling procedure as for our lightweight feed-forward networks. 
We train separate sequence-classification heads for each of the five tasks $a,w,s,ws, \text{and }aws$ as required by our experimental setup.
For computational reasons, we restrict LLM experiments to the 3-agent configuration with results presented in Table~\ref{tab:eval_llm}. 
On our infrastructure, each fine-tuning run takes approximately 30--120 minutes, depending on model size and task, when trained on a single NVIDIA H200 GPU.

\section{Experimental Results }
\label{sec:evaluation}
We train and evaluate the ANN models, with each model trained, validated, and evaluated on a dataset of collectively $1000\times n$ samples per label to ensure sufficient samples.
The dataset is split following the partitioning scheme mentioned above.
The evaluation results presented in Table~\ref{tab:eval_ff} demonstrate that while the feed-forward models can learn basic responsibility notions, the structural complexity of the games scales exponentially with the number of agents, presenting specific challenges for learning.

\begin{table}[hbt]
    \centering
    \resizebox{0.95\linewidth}{!}{
    \begin{tabular}{clccccr}
        \toprule
        % \toprule
         $n_\mathtt{agt}$&Model& P    & R    & F$_1$&Acc.  &Duration \\
         \midrule
         \multirow{5}{*}{3} % 
         &$\mathcal{M}_a$    &87.04 &98.43 &92.38 &92.38 &33.59\\ % 
         &$\mathcal{M}_w$    &66.99 &78.41 &72.25 &71.58 &38.97\\ % 
         &$\mathcal{M}_s$    &70.77 &68.91 &69.83 &70.55 &35.09\\ % 
         &$\mathcal{M}_{ws}$ &66.07 &79.57 &72.20 &71.05 &70.32\\ % 
         &$\mathcal{M}_{aws}$&66.71 &88.17 &76.22 &77.79 &109.74\\ %
         \midrule
         \multirow{5}{*}{4} % 
         &$\mathcal{M}_a$    &93.81 &98.60 &96.15 &97.19 &56.83\\ % 
         &$\mathcal{M}_w$    &69.74 &72.27 &70.98 &70.65 &65.92\\ % 
         &$\mathcal{M}_s$    &66.31 &70.07 &68.14 &67.23 &58.57\\ % 
         &$\mathcal{M}_{ws}$ &63.67 &75.50 &69.09 &67.72 &122.52\\ % 
         &$\mathcal{M}_{aws}$&72.56 &77.21 &74.81 &76.75 &163.45\\ %
         \midrule
         \multirow{5}{*}{5} % 
         &$\mathcal{M}_a$    &94.86 &99.25 &97.01 &97.22 &34.22\\ %
         &$\mathcal{M}_w$    &73.25 &74.92 &74.08 &73.40 &42.87\\ % 
         &$\mathcal{M}_s$    &70.29 &75.37 &72.74 &71.24 &43.50\\ % 
         &$\mathcal{M}_{ws}$ &69.49 &77.77 &73.40 &71.69 &96.85\\ % 
         &$\mathcal{M}_{aws}$&75.68 &87.33 &81.09 &80.25 &99.55\\ %
         \bottomrule
    \end{tabular}
    }
    \caption{Evaluation results of models trained with cross-entropy loss. Precision (P), recall (R), F$_1$ score (F$_1$), and accuracy (Acc.) are in percentages. Duration is in seconds.}
    \label{tab:eval_ff}
\end{table}

\paragraph{The learnable active.} The models for active responsibility ($\mathcal{M}_a$)  demonstrate substantially stronger performance across configurations. 
The binary F$_1$ scores remaining slightly lower than accuracy suggests some bias in class-based predictive performances of these models.
Notably, the recall for these models consistently outpaces precision.
Our extended analysis indicates that the bias slightly tilts towards the negative class.

\paragraph{The challenging passive.}
The standalone 
models for weak and strong 
passive responsibility  ($\mathcal{M}_w \text{~and~} \mathcal{M}_s$) struggle more than models for the active notion across configurations, exhibiting significantly lower scores across the board. 
This empirical discrepancy highlights the inherent difficulty of learning passive responsibilities. 
Furthermore, the time required for
training models
for
weak passive responsibility is generally higher than for other models with identical hyperparameters, indicating a slower convergence rate.
% to capture the notion.

\paragraph{Joint  models.} %\elnote{I rephrased the title of this paragraph} 
The models trained on the combined datasets for weak- and strong-passive responsibility ($\mathcal{M}_{ws}$) and those trained on the combined datasets for all three notions ($\mathcal{M}_{aws}$) provide a structural compromise.
% by leveraging multi-task learning.\elnote{I rephrased this paragraph. Ok?} \elnote{It is not clear here whether we do multi-task learning or we simply merge the datasets.}
% \dn{Initially I did multitask learning with additional loss for strong-passive in the combined passive model but then I removed it.}
While the combined passive model $\mathcal{M}_{ws}$ demonstrated an on-par performance compared to its independent counterparts, the unified model $\mathcal{M}_{aws}$ suffered considerable degradation compared to $\mathcal{M}_{a}$.
This highlights that while learning the tasks jointly on the same passive types of responsibility appears to stabilise the network's understanding of the difficult passive notions, mixing active and passive types is detrimental to the model's performance, rendering its behaviours close to the active counterpart's, yet for worse overall capability.

\paragraph{Training time trajectory.}
The duration metrics---measured on Apple M4 iGPU---highlight the computational complexity associated with the Boolean state space. 
Training times roughly double when moving from 3 to 4 agents due to the increased sample and architectural complexity that results in higher input dimensions and bulkier neural layers.
Training durations decreasing for $5$ 
agents is not indicative of an easier learning task, but rather points to early stopping triggering in fewer epochs as the model rapidly converges to its maximum predictive capacity for the configuration without further generalisation improvements compared to others.

\paragraph{Comparison with LLMs.}
Table~\ref{tab:eval_llm} presents the F$_1$ scores for active ($a$), weak passive ($w$), strong passive ($s$), combined passive ($ws$), and unified ($aws$) responsibility tasks on the test segment of games with three agents, comparing fine-tuned LLMs against our specialised feed-forward model.
\begin{table}[hbt] % yo!
    \centering
    \resizebox{0.95\linewidth}{!}{
    \begin{tabular}{lrccccc}
        \toprule
         Model           & Size& $a$  &  $w$  & $s$   & $ws$  & $aws$\\
         \midrule
         \texttt{Mistral}& 7B & 51.22 & 47.13 & 46.37 & 46.30 & 47.12\\ 
         \texttt{Octen}  & 8B & 54.31 & 46.29 & 49.85 & 49.05 & 52.58\\ 
         \texttt{Qwen3}  & 8B & 58.11 & 53.31 & 51.07 & 51.73 & 53.98\\ 
         \midrule
         \texttt{Qwen3}  &0.6B& 56.98 & 42.46 & 43.21 & 42.12 & 56.36 \\ 
         \texttt{Qwen3}  &4B  & 59.14 & 44.62 & 42.89 & 44.30 & 50.24\\ %
         \texttt{Qwen3}  &27B & 60.06 & 51.36 & 52.52 & 52.43 & 56.83\\ 
         \midrule
         Ours            &40K & 95.92 & 72.25 & 69.83 & 72.20 & 76.22\\ 
         \bottomrule
    \end{tabular}
    }
    \caption{F$_1$ scores on the test segment of games with three agents for all scenarios. LLMs are fine-tuned with the same protocol as our feed-forward model.}
    \label{tab:eval_llm}
\end{table}
Several key observations can be drawn from these results.
% regarding both the efficacy of our fine-tuned model and the intrinsic difficulty of the responsibility sub-tasks.
Firstly, all fine-tuned, top-ranked LLMs exhibit limited learning efficacy on this benchmark, with F$_1$ scores peaking around $60\%$ for active and clustered around $46$--$53\%$ for passive notions -- around that of a random classifier.
This suggests that standard supervised fine-tuning does not equip these models with the capability required to capture the underlying responsibility notions embedded in the input.
Secondly, our lightweight neural model substantially outperforms all the fine-tuned LLMs across all categories.
The gap in performance indicates that a small but task-specific ANN model still holds an edge over LLMs as it learns the logical properties that characterize responsibility better in this task.
Lastly, our extended experimental results on models of different sizes in the same \texttt{Qwen3} family reflect a weak correlation between a model's size and its fine-tuned learning capability for responsibility. %
The smallest 0.6B model of the \texttt{Qwen3} family obtains scores that are among the lowest, while the larger 4B, 8B, and 27B variants show gradual but modest improvements.
The performance hiccup of the \texttt{Qwen3} 4B model on the $aws$ configuration is reflective of the model's confusion when learning is entirely ineffective, highlighting that up-sizing the model does not always guarantee higher performance in this difficult mixed-notions configuration.
Due to computational resources and licensing limitations, we keep a more systematic scaling study for future work. 
Nonetheless, these initial results suggest that simply increasing LLM size is insufficient to learn this classification task efficiently.

\section{Conclusion}
\label{sec:conclusion}
We have studied the learnability of three formal notions of responsibility in Boolean games in which all agents share a common goal. On the theoretical side, we provide results about the learnability of each of these notions. Under conjunctive goals, each notion is efficiently PAC-learnable. Under partitioned CNF goals, active and weak passive responsibility are PAC-learnable with polynomially many examples. Under non-partitioned CNF goals, strong passive responsibility is not efficiently PAC-learnable unless $\mathrm{NP} \subseteq \mathrm{P/poly}$. Finally, when goals are unrestricted and not part of the input, none of the three notions is PAC-learnable. These results together demonstrate that restricting the structure of the goal formula is necessary for learnability, and is thus not merely a modeling convenience. On the empirical side, it is apparent that in the context of CNF games, active responsibility is the easiest to learn, followed by weak passive responsibility, with the notion of strong passive responsibility remaining the hardest. We observe that models trained on the combined datasets for weak and strong passive responsibility maintain comparable performance. In contrast, performance decreases when models are trained on the combined datasets for all three notions of responsibility. On the LLM side, performance remains close to chance for the passive notions, but models fine-tuned on the combined passive datasets perform on par with those fine-tuned on each passive notion separately, so a single fine-tuning run suffices for both passive notions.

There are a few interesting avenues for future work in light of these results. For one, it would be worthwhile to gauge learnability of other moral concepts that we would want LLMs to understand (e.g. harm, blame, honesty) and how this compares to responsibility. Another interesting direction for future work would be to extend our 
analysis from binary to graded notions of responsibility. 
Different formal accounts of degrees of responsibility have been 
proposed in the literature, notably within the framework of 
structural causal models \cite{ChocklerHalpern2004} and within 
the framework of STIT logic \cite{LoriniSchwarzentruber2011}. 
We plan to investigate how such quantitative notions of 
responsibility can be captured within the framework of Boolean 
games and to study their learnability from both theoretical 
and empirical perspectives. In particular, we aim to understand 
whether moving from binary to graded responsibility attribution 
introduces additional challenges in terms of learnability and 
whether these challenges depend on the logical structure of 
the agents' goals.

% \elnote{I do not understand this paragraph. }\dn{For the empirical experiments? It means that it's worth it to fine-tune a single LLM for both passive notions.}
% On the empirical side, 
% ...\joelnote{To be filled in by Duy}

%In the context of this present work, it would also be useful to find out what the most complex (efficiently) PAC-learnable goal formulas for each notion of responsibility are, going beyond CP and CNF formulas, so as to be clearer about what notions of responsibility may be understood in real-world contexts potentially requiring more complex goals.

\section*{Acknowledgments}
This work is supported by 
the ANR  project DesiRes
``Designing Artificial Reasoners for
Communication'' (Grant
ANR-25-CE23-7498) and  the TIRIS project CaRe
``Caring about Others: 
AI and Psychology Meet to Model and Automate Collective
Reasoning''. 

This work  has also  received funding from the European Union's Horizon Europe research and innovation programme under the Marie Skłodowska-Curie Actions Doctoral Networks (Grant Agreement No 101227080 -- SPRING). It is therefore funded by the European Union. Views and opinions expressed are however those of the author(s) only and do not necessarily reflect those of the European Union or the European Research Executive Agency (REA). Neither the European Union nor the granting authority can be held responsible for them.

\bibliography{aaai2027}

% Check whether the conference requires a reproducibility checklist to be included in the paper.
% If so, you can uncomment the following line and ajust the path to include it.
% \input{ReproducibilityChecklist.tex}

\appendix

\section{Proofs}
% Technical appendices with additional results, figures, graphs, and proofs may be submitted with the paper submission before the full submission deadline (see above). You can upload a ZIP file for videos or code, but do not upload a separate PDF file for the appendix. There is no page limit for the technical appendices. 

% Note: Think of the appendix as ``optional reading'' for reviewers. The paper must be able to stand alone without the appendix; for example, adding critical experiments that support the main claims to an appendix is inappropriate. 

\subsection{Proof of Theorem 1}

\begin{proof}

    \textbf{(1)} We first show the efficient PAC-learnability of $f_{w}$, which with conjunctive
    goals is of the form $f_{w}: f_{CP}(X, i) \rightarrow \{0, 1\}$, taking as an input a strategy
    profile $X$ and agent $i$ from some single-goal Boolean game $\Gamma$ and representing the
    relevant information from these in a single row vector by running it through the embedding
    function, and outputting a 1 or 0 for whether or not the agent is responsible for the outcome
    $\gamma$ resulting from this strategy profile being played.

    We begin by defining a ``decoding'' function $f_{dec}: \{0, 1\}^{d_1} \rightarrow (\{0, 1\}^4)^n$
    that further modifies the representation of the information in the embedding vector, where
    $d_1 = n(m + 3) + m$ with $n$ being the number of variables in the game and $m$ the number of
    players in the game. $f_{dec}$ maps the embedding vector to an $n$-tuple
    $(x_1, \dots, x_n) \in (\{0, 1\}^4)^n$, where the $j$th component is defined as:

    \begin{equation*}
        x_j = (\alpha(j), \beta(j), X(p_j), [\pi(p_j) = i]) \in \{0, 1\}^4
    \end{equation*}

    where $\alpha(j) = 1$ iff $p_j$ appears positively in $\gamma$, $\beta(j) = 1$ iff $p_j$ appears
    negatively in $\gamma$, $X(p_j)$ represents the value of $p_j$ under $X$, and
    $[\pi(p_j) = i] = 1$ iff player $i$ controls $p_j$. That is to say, $f_{dec}$ maps the embedding
    vector to an $n$-long vector where each component yields information about a given variable's
    contribution to $\gamma$ and whether the queried player controls it.

    We note that $\alpha(j)$ sits at fixed position $j$ of $\textbf{G}$, recoverable in $O(1)$ time,
    $\beta(j)$ is at fixed position $n + j$ in $\textbf{G}$ and thus recoverable in $O(1)$ time, and
    $X(p_j)$ sits at fixed position $2n + j$ and is then also recoverable in $O(1)$ time. Meanwhile,
    $[\pi(p_j) = i]$ is recoverable in $O(m)$ time (since it is necessary to scan through the
    entries of $\Pi$ for $p_j$ to identify which player controls it, then check whether it is $i$).
    Recovering the first three components of $x_j$ is thus $O(n)$ time total across all $n$
    variables, and $O(mn)$ for the fourth, thus giving $f_{dec}$ an overall cost of $O(mn)$,
    polynomial in $m, n$.

    Next, we define two functions, $h_1, h_2: \{0, 1\}^4 \rightarrow \{0, 1\}$. $h_2$ may be thought
    of as our ``falsification indicator'', checking whether $p_j$ occurs in $\gamma$ and falsifies
    its literal under $X$, defined precisely as:

    \begin{equation*}
        h_2(x_j) = [\alpha(j) \land \neg X(p_j)] \vee [\beta(j) \land X(p_j)]
    \end{equation*}

    Note that $h_2(x_j) = 0$ whenever $p_j$ does not occur in $\gamma$. $h_1$ may be thought of as a
    responsibility indicator, checking whether, if the literal of $p_j$ is falsified, then player
    $i$ controls $p_j$, and whether $p_j$ does not occur in $\gamma$ with both signs (which would
    make $\gamma$ unsatisfiable):

    \begin{equation*}
        h_1(x_j) = (\neg h_2(x_j) \vee [\pi(p_j) = i]) \land \neg(\alpha(j) \land \beta(j))
    \end{equation*}

    Then we define $g_{w}: (\{0, 1\}^4) ^n\rightarrow \{0, 1\}$ as:

    \begin{equation*}
        g_{w}(x_1, \dots, x_n) = (\bigvee^n_{j = 1} h_2 (x_j)) \land (\bigwedge^n_{j = 1} h_1(x_j))
    \end{equation*}

    where the first conjunct checks if at least one literal in $\gamma$ is falsified under $X$ (so
    that $\gamma$ is false), and where the second conjunct checks whether $\gamma$ is satisfiable
    and every falsified literal in $\gamma$ involves a variable controlled by $i$, so that $i$ can
    satisfy $\gamma$ by switching its own variables.

    Given all this, we now observe that the target function $f_{w}$ (after applying $f_{CP}$)
    factors as $g_{w} \circ f_{dec}$. Yet we may observe further that the learner does not need to
    learn $f_{dec}$, so it may be applied as a preprocessing step \footnote{This is because
    $f_{dec}$ is fixed and known, determined entirely by the dimensions $m$ and $n$ of the game and
    the indices, which are all recoverable from the input.}, which reduces the problem of learning
    $f_{w}$ to the problem of learning $g_{w}$.

    In this case, the hypothesis class is the template class $\mathcal{T}_n$ of functions of the
    form $\hat{g} \circ f_{dec}$, where:

    \begin{equation*}
        \hat{g}(x_1, \dots, x_n) = (\bigvee^n_{j = 1} g_2(x_j)) \land (\bigwedge^n_{j = 1} g_1 (x_j))
    \end{equation*}

    for arbitrary $g_1, g_2: \{0, 1\}^4 \rightarrow \{0, 1\}$, where the true target is
    $g_1 = h_1$, $g_2 = h_2$. Given that an arbitrary $\hat{g}$ is determined by two functions
    $g_1, g_2: \{0, 1\}^4 \rightarrow \{0, 1\}$, each chosen among $2^{16}$, the number of candidate
    pairs for $\hat{g}$ is at most $2^{32}$, a constant independent of $n$ and $m$.

    Now, we observe that $\mathcal{T}_n$ is finite with $|\mathcal{T}_n| \leq 2^{32}$. By the
    standard PAC learning bound for finite hypothesis classes \citep{Mohri_2012}, a sample of size:

    \begin{equation*}
        N \geq \frac{1}{\varepsilon} (32 ln 2 + ln \frac{1}{\delta})
    \end{equation*}

    suffices to ensure that, with probability at least $1 - \delta$, any hypothesis in
    $\mathcal{T}_n$ consistent with all training examples has true error at most $\varepsilon$. This
    bound is polynomial in $\frac{1}{\varepsilon}$ and $\frac{1}{\delta}$, and is entirely
    independent of $n$ and $m$. Since the true target $f_{w}$ is in $\mathcal{T}_n$ by construction,
    a consistent hypothesis is guaranteed to exist, and any surviving hypothesis after elimination
    achieves zero training error and generalizes with the above guarantee.

    For the algorithm, we enumerate all $2^{32}$ candidate pairs $(g_1, g_2)$. Then, for each
    training example, we apply $f_{dec}$ to obtain $x_1, \dots, x_n$ in polynomial time, and then for
    each candidate pair, we compute $\hat{g}(x_1, \dots, x_n)$ and discard any candidate inconsistent
    with $y$. Then, we output any surviving hypothesis. We note that this costs
    $O(mn + 2^{32} \cdot n)$ per example ($O(mn)$ to decode, $O(n)$ to evaluate each candidate, with
    the constant $2^{32}$ being independent of the problem parameters). The total runtime is then
    polynomial in $n, m, \frac{1}{ \varepsilon}$, and $\frac{1}{\delta}$, and the output hypothesis
    is evaluable in time $O(mn)$.

    Given that the sample size and runtime are both polynomial, and the bounds hold uniformly in
    $n$, the family $\mathcal{T} = (\mathcal{T}_n)$ is efficiently PAC-learnable, and $f_{w}$ with
    it. As $f_{w}$ and $f_{s}$ coincide under conjunctive goals, the proof suffices also for showing
    the efficient PAC-learnability of $f_{s}$ under conjunctive goals. (Indeed, if $i$ is weakly
    passively responsible at $X$, the alternative $X'_i$ satisfying all of $i$'s literals in
    $\gamma$ weakly dominates $X_i$: condition (ii) holds vacuously, as $X_i$ falsifies one of
    $i$'s literals, and condition (i) is witnessed by the other agents satisfying their literals.)

    \textbf{(2)} We next show the efficient PAC-learnability of $f_{a}$. We reuse $f_{dec}$ from part
    \textbf{(1)}, mapping the embedding vector to $(x_1, \dots, x_n) \in (\{0, 1\}^4)^n$, where each
    component is $x_j = (\alpha(j), \beta(j), X(p_j), [\pi(p_j) = i])$. We define functions
    $h^a_1, h^a_2: \{0, 1\}^4 \rightarrow \{0, 1\}$ as:

    \begin{equation*}
        h^a_2(x_j) = [\pi(p_j) = i] \land h_2(x_j), \qquad h^a_1(x_j) = \neg(\alpha(j) \land \beta(j))
    \end{equation*}

    where $h_2$ is defined as in part \textbf{(1)}. Intuitively, $h^a_2(x_j) = 1$ iff $i$ controls
    $p_j$ and $p_j$ falsifies its literal under $X$, and $h^a_1(x_j) = 1$ iff $p_j$ does not occur in
    $\gamma$ with both signs. Then we define $g_{a}: (\{0, 1\}^4)^n \rightarrow \{0, 1\}$ as:

    \begin{equation*}
        g_{a}(x_1, \dots, x_n) = (\bigvee^n_{j = 1} h^a_2(x_j)) \land (\bigwedge^n_{j = 1} h^a_1(x_j))
    \end{equation*}

    The first conjunct checks whether $i$'s own choice falsifies some literal of $\gamma$, which
    guarantees $\neg\gamma$ whatever the other agents do; conversely, if every literal of $i$ is
    satisfied, the other agents can satisfy theirs whenever $\gamma$ is satisfiable. The second
    conjunct checks that $\gamma$ is satisfiable, i.e.\ condition (ii) of
    Definition~\ref{def:active}. We note that the target function $f_{a}$ (after applying
    $f_{CP}$) factors as $g_{a} \circ f_{dec}$. Using a parallel justification as in part
    \textbf{(1)}, we claim that the problem of learning $f_{a}$ can be reduced to the problem of
    learning $g_{a}$. Since $g_a$ has the same shape as $g_w$, $f_a$ lies in the template class
    $\mathcal{T}_n$ of part \textbf{(1)}, with true target $g_1 = h^a_1$, $g_2 = h^a_2$. The sample
    bound and the elimination algorithm of part \textbf{(1)} thus apply unchanged, giving a
    sufficient sample size of:

    \begin{equation*}
        N \geq \frac{1}{\varepsilon} (32 ln 2 + ln \frac{1}{\delta})
    \end{equation*}

    and a total runtime polynomial in $n, m, \frac{1}{\varepsilon}$, and $\frac{1}{\delta}$,
    making $f_{a}$ efficiently PAC-learnable.

\end{proof}

\subsection{Proof of Theorem 2}

\begin{proof}

    We begin by showing that $f_{a}, f_{w}$, and $f_{s}$ are learnable for each fixed $n$. We may
    recall that, for a fixed $n$ and $m$, the output vector of the CNF embedding
    $f_{CNF}: St^\Gamma \times \mathbb{AGT} \rightarrow \{0, 1\}^{d_2}$ has size
    $d_2 = 2n^2 + n(m + 1) + m$, dependent only on $n$ and $m$, due to the fact that the embedding's
    $V$ component is fixed at $2n^2$ digits by construction. Thus, for any CNF goal $\gamma$ over $n$
    variables and $m$ agents, the domain of the target functions $f_{a}, f_{w}$ and $f_{s}$ after
    applying $f_{CNF}$ is a subset of the finite set $\{0, 1\}^{d_2}$. Now consider the class
    $H = \{h: \{0, 1\}^{d_2} \rightarrow \{0, 1\}\}$ of all Boolean functions on this domain. With
    $|\{0, 1\}^{d_2}| = 2^{d_2}$ finite, $H$ is also finite, with $|H| = 2^{2^{d_2}}$. Since $H$ is
    finite, its VC dimension satisfies \citep[p.~56]{Mohri_2012}:

    \begin{equation*}
        \mathrm{VCdim}(H) \leq \log_2|H| = 2^{d_2}
    \end{equation*}

    This bound is finite, so by the fundamental theorem of PAC learning
    \citep[p.~72]{Shalev-Shwartz_2014}, a sample of size:

    \begin{equation*}
        N \geq O\left(\frac{2^{d_2}\log(1/ \varepsilon) + \log(1 / \delta)}{\varepsilon}\right)
    \end{equation*}

    ensures that, with probability of at least $1 - \delta$, any consistent hypothesis has true error
    at most $\varepsilon$. As each $f_{a}, f_{w}, f_{s}$ composed with $f_{CNF}$ is itself a function
    from $\{0, 1\}^{d_2} \rightarrow \{0, 1\}$, each lies in $H$ by construction. Thus, a consistent
    hypothesis is guaranteed to exist for each, and all three notions are learnable for each fixed
    $n$ under CNF goals. However, this sample complexity is exponential in $d_2$, and thus in $n$, so
    it does not establish PAC-learnability of the family indexed by $n$ in the sense of
    Definition~\ref{def:pac}.

    If we restrict our CNF formulas to a ``partitioned'' form, where each variable appears in at most
    one conjunct, we may observe that the sample complexity is only polynomial for learning $f_{a}$
    and $f_{w}$. Note that a partitioned CNF without empty clauses is always satisfiable, as its
    clauses share no variables, so condition (ii) of Definition~\ref{def:active} holds automatically.
    These proofs are shown below, beginning with $f_{a}$.

    \textbf{(1)} We begin by showing that $f_{a}$ is PAC-learnable with polynomial sample size for
    CNF goals with partition structure, where $f_{a}: f_{CNF}(X,i) \rightarrow \{0, 1\}$. We take
    $\gamma = C_1 \land \dots \land C_k$, $k \leq n$ to be the group goal, where each $C_\ell$ is a
    disjunction of literals and where each variable appears in at most one clause. We define a
    decoding function
    $f_{dec}: \{0, 1\}^{d_2} \rightarrow (\{0, 1\}^{4 + \lceil \log_2(k+1) \rceil})^n$, mapping the
    CNF embedding vector of length $d_2 = 2n^2 + n(m + 1) + m$ to a vector of length $n$, where the
    $j$th component is:

     \begin{align*}
        x_j = (\alpha(j), \beta(j)&, X(p_j), [\pi(p_j) = i], \mathit{clause}(j)) \\
        & \in \{0, 1\}^{4 + \lceil \log_2(k+1) \rceil}
    \end{align*}

    where $\mathit{clause}(j) \in \{0, 1, \dots, k\}$ is the index of the clause in which $p_j$
    appears, with $\mathit{clause}(j) = 0$ if $p_j$ occurs in no clause, encoded in
    $\lceil \log_2(k+1) \rceil$ bits. Here $\alpha(j) = 1$ iff $(V^+_\ell)_j = 1$ for some $\ell$, and
    $\beta(j) = 1$ iff $(V^-_\ell)_j = 1$ for some $\ell$; since each variable appears in at most one
    clause, these determine the sign of each occurrence. The remaining components are as in the proof
    of Theorem 1. Specifically, clause membership is recovered by scanning $V$ for the block $V_\ell$
    containing a 1 at position $j$ of $V^+_\ell$ or $V^-_\ell$, and only then recorded as a
    $\lceil \log_2(k+1)\rceil$-bit binary integer. The total cost of $f_{dec}$ is $O(n^2)$, given the
    same arguments for recovery time of $\alpha$, $\beta$, and $\pi$ from the proof for Theorem 1,
    and then additional recovery time for a variable's clause. As before, since $f_{dec}$ is a fixed
    preprocessing step, the problem of learning $f_{a}$ reduces to learning
    $g_{a}: (\{0, 1\}^{4 + \lceil \log_2 (k+1) \rceil})^n \rightarrow \{0, 1\}$, where
    $f_{a} = g_{a} \circ f_{dec}$.

    With the clause index available as additional input, the global target function is:

    \begin{equation*}
        g_{a}(x_1, \dots, x_n) = \bigvee^k_{\ell = 1} \bigwedge_{\{j: \mathit{clause}(j) = \ell\}} ([\pi(p_j) = i] \land \neg \mathit{sat}(x_j))
    \end{equation*}

    with $\mathit{sat}(x_j) = (\beta(j) \land \neg X(p_j)) \vee (\alpha(j) \land X(p_j))$ checking
    whether the played value of $p_j$ satisfies its literal in the goal formula. Intuitively, then,
    the inner conjunction checks whether every literal of $C_\ell$ is controlled by $i$ and falsified
    under $X$, and the outer disjunction checks whether some clause is of this kind. Since clauses
    share no variables, the other agents can jointly satisfy every clause containing at least one of
    their variables, so $i$'s choice guarantees $\neg\gamma$ iff some clause is entirely controlled
    and falsified by $i$. Together with the satisfiability of $\gamma$, this correctly implements
    active responsibility for partitioned CNF goals. Then, the hypothesis class is the template class:

    \begin{equation*}
        \mathcal{T}^a_n = \{\hat{g} \circ f_{dec}\}
    \end{equation*}

    with:

    \begin{equation*}
        \hat{g}(x_1, \dots, x_n) = \bigvee^k_{\ell = 1} \bigwedge_{\{j: \mathit{clause}(j) = \ell \}} \hat{h}(x_j)
    \end{equation*}

    where $\hat{h} : \{0, 1\}^{4 + \lceil \log_2(k+1) \rceil} \rightarrow \{0, 1\}$ is arbitrary and
    the true target is $\hat{h} = [\pi(p_j) = i] \land \neg \mathit{sat}(x_j)$. The domain of the
    local functions $\hat{h}$ has size $2^{4 + \lceil \log_2 (k+1) \rceil}$, so the number of
    candidate functions is:

    \begin{equation*}
        |\mathcal{T}^a_n| = 2^{2^{4 + \lceil \log_2 (k+1) \rceil}}
    \end{equation*}

    Since $k \leq n$, we have $\lceil \log_2(k+1)\rceil = O(\log n)$, so the domain really has size
    $2^{4 + O(\log n)} = O(n)$, yielding:

    \begin{equation*}
        |\mathcal{T}^a_n| = 2^{O(n)}
    \end{equation*}

    Since $\mathcal{T}^a_n$ is finite, its VC dimension satisfies \citep[p.~56]{Mohri_2012}:

    \begin{equation*}
        \mathrm{VCdim}(\mathcal{T}^a_n) \leq \log_2|\mathcal{T}^a_n| = O(n)
    \end{equation*}

    Then, by the fundamental theorem of PAC learning \citep[Theorem 6.8]{Shalev-Shwartz_2014}, a sample
    of size:

    \begin{equation*}
        N \geq O\left(\frac{n \log(1/\varepsilon) + \log(1/ \delta)}{\varepsilon}\right)
    \end{equation*}

    suffices to ensure that, with probability of at least $1 - \delta$, any consistent hypothesis has
    true error at most $\varepsilon$. This is polynomial in $n$, $1/\varepsilon$, and $1/\delta$. The
    true target $f_{a}$ is then in $\mathcal{T}^a_n$, so a consistent hypothesis is guaranteed to
    exist. Thus, $f_{a}$ is PAC-learnable, as a member of $\mathcal{T}^a$, under partitioned CNF
    goals with polynomial sample complexity.

    \textbf{(2)} We next show that $f_{w}$ is PAC-learnable with polynomial sample size for CNF
    goals with partition structure. As in part \textbf{(1)}, we take
    $\gamma = C_1 \land \dots \land C_k$, $k \leq n$ to be the group goal, where each $C_\ell$ is a
    disjunction of literals and where each variable appears in at most one clause. Again, we employ
    the version of $f_{dec}$ in part \textbf{(1)} accounting for clause membership as follows:

    \begin{align*}
        x_j = (\alpha(j), \beta(j)&, X(p_j), [\pi(p_j) = i], \mathit{clause}(j)) \\
        &\in \{0, 1\}^{4 + \lceil \log_2(k+1) \rceil}
    \end{align*}

    Employing similar reasoning as in part \textbf{(1)}, we conclude that the cost of $f_{dec}$
    remains $O(n^2)$. Again, we note also that $f_{dec}$ may be fixed as a preprocessing step, and the
    problem of learning $f_{w}$ reduces to learning
    $g_{w}: (\{0, 1\}^{4 + \lceil \log_2 (k+1) \rceil})^n \rightarrow \{0, 1\}$, where
    $f_{w} = g_{w} \circ f_{dec}$.

    We recall the literal satisfaction indicator
    $\mathit{sat}: \{0, 1\}^{4 + \lceil \log_2 (k+1) \rceil} \rightarrow \{0, 1\}$ from part
    \textbf{(1)}:

    \begin{equation*}
        \mathit{sat}(x_j) = (\beta(j) \land \neg X(p_j)) \vee (\alpha(j) \land X(p_j))
    \end{equation*}

    where, intuitively, $\mathit{sat}(x_j) = 1$ iff $p_j$ satisfies its literal in $\gamma$ under $X$.
    We then define two clause-level predicates. For each clause $C_\ell$:

    \begin{equation*}
        \mathit{falsified}(\ell) = \bigwedge_{\{j: \mathit{clause}(j) = \ell\}} \neg \mathit{sat}(x_j)
    \end{equation*}

    where, intuitively, $\mathit{falsified}(\ell) = 1$ iff every literal in $C_\ell$ is falsified
    under $X$, and:

    \begin{equation*}
        \mathit{fixable}(\ell) = \bigvee_{\{j: \mathit{clause}(j) = \ell\}} [\pi(p_j) = i]
    \end{equation*}

     where, intuitively, $\mathit{fixable}(\ell) = 1$ iff at least one literal in $C_\ell$ is
     controlled by $i$, meaning $i$ can unilaterally satisfy $C_\ell$ by switching that variable. Now,
     we define:

     \begin{align*}
         g_{w}(x_1, \dots, x_n) = &\Big(\bigvee^{k}_{\ell = 1} \mathit{falsified}(\ell)\Big) \land \Big(\bigwedge^{k}_{\ell = 1} \neg \mathit{falsified}(\ell) \\
         &\vee \mathit{fixable}(\ell)\Big)
     \end{align*}

    The first conjunct checks whether $\gamma$ is false under $X$, i.e.\ that at least one clause is
    fully falsified, while the second conjunct checks whether every falsified clause is ``fixable''
    by $i$, i.e.\ that they each contain at least one of $i$'s variables. Since clauses share no
    variables, $i$ can repair all falsified clauses simultaneously without affecting the others.

    The hypothesis class then is the template class $\mathcal{T}^w_n$ of functions of the form
    $\hat{g} \circ f_{dec}$ where:

    \begin{equation*}
        \hat{g}(x_1, \dots, x_n) = \Big(\bigvee^k_{\ell = 1} \widehat{\mathit{fals}}(\ell)\Big) \land \Big(\bigwedge^k_{\ell = 1} \neg \widehat{\mathit{fals}}(\ell) \vee \widehat{\mathit{fix}}(\ell)\Big)
    \end{equation*}

    with $\widehat{\mathit{fals}}(\ell) = \bigwedge_{\{j\,:\,\mathit{clause}(j)=\ell\}} \hat{h}_1(x_j)$
    and $\widehat{\mathit{fix}}(\ell) = \bigvee_{\{j\,:\,\mathit{clause}(j)=\ell\}} \hat{h}_2(x_j)$,
    for arbitrary $\hat{h}_1, \hat{h}_2 : \{0,1\}^{4+\lceil \log_2(k+1)\rceil} \to \{0,1\}$,
    with the true targets being $\hat{h}_1 = \neg \mathit{sat}$ and $\hat{h}_2 = [\pi(p_j) = i]$.
    The number of candidate pairs $(\hat{h}_1, \hat{h}_2)$ is:

\begin{equation*}
    |\mathcal{T}^w_n|
    = \left(2^{2^{4+\lceil \log_2(k+1)\rceil}}\right)^2
    = 2^{2^{5+\lceil \log_2(k+1)\rceil}}.
\end{equation*}

Since $k \leq n$, we have $\lceil \log_2(k+1)\rceil = O(\log n)$, so the local domain has size
$2^{4+O(\log n)} = O(n)$, yielding $|\mathcal{T}^w_n| = 2^{O(n)}$. Since $\mathcal{T}^w_n$ is finite,
its VC dimension satisfies \citep[p.~56]{Mohri_2012}\footnote{This result is technically
stated as an exercise for the reader in the book, but it follows straightforwardly by the fact that
if $\mathcal{H}$ shatters $d$ points, then $|\mathcal{H}| \geq 2^d$, hence
$d \leq \log_2|\mathcal{H}|$.}:

\begin{equation*}
    \mathrm{VCdim}(\mathcal{T}^w_n) \leq \log_2 |\mathcal{T}^w_n| = O(n).
\end{equation*}

Then, by the fundamental theorem of PAC learning \citep[p.~72]{Shalev-Shwartz_2014}, a sample of
size:

\begin{equation*}
    N \geq O\left(\frac{n \log(1/\varepsilon) + \log(1/\delta)}{\varepsilon}\right)
\end{equation*}

suffices to ensure that, with probability at least $1 - \delta$, any consistent hypothesis has true
error at most $\varepsilon$. This is polynomial in $n$, $\frac{1}{\varepsilon}$, and
$\frac{1}{\delta}$. The true target $f_{w}$ is in $\mathcal{T}^w_n$ so a consistent hypothesis is
guaranteed to exist. Thus $f_{w}$ is PAC-learnable, as a member of $\mathcal{T}^w$, under
partitioned CNF goals with polynomial sample complexity.

\end{proof}

\subsection{Proof of Theorem 3}

\begin{proof}
    We prove Theorem 3 via a series of lemmas. To begin, we prove Lemma \ref{lem:evalhardness}, stated as follows:

    \begin{lemma}\label{lem:evalhardness}
        There is a polynomial-time map sending each CNF formula $\varphi$ to an instance $(\Gamma, X, i)$ with a CNF goal such that $f_s(\Gamma, X, i) = 1$ iff $\varphi$ is satisfiable, and such that formulas of the same length are mapped to instances with the same number of variables. In particular, evaluating $f_s$ with CNF goals is NP-hard.
    \end{lemma}

\begin{proof}
Let $\varphi$ be a CNF formula of length $L$ over variables $P$, and let $N(L) = L + 1$. As every
variable and every clause of $\varphi$ takes at least one symbol, $\varphi$ has at most $L$ variables and at most $L$ clauses. Let $q$ be a fresh variable, and add fresh dummy variables, occurring in no clause, until there are exactly $N(L)$ variables in total. Let $\Gamma$ be the game in which a single agent $i$ controls all variables and the goal is $\gamma = \varphi \wedge q$, which is again a CNF. As $\gamma$ has at most $L + 1 = N(L)$ clauses, the encoding $f_{CNF}$ is defined. Let $X$ set all variables to false. Since $q$ is false, $X \not\models \gamma$.

As $i$ controls all variables, $\Phi_{-i} = \emptyset$. Hence $i$ is weakly passively responsible at
$X$ iff some $X' \subseteq \mathbb{P}$ satisfies $\gamma$. Likewise, for $X'_i \in \mathit{St}^\Gamma_i$,
condition (i) of weak dominance reduces to $X'_i \models \gamma$, as $X_i \not\models \gamma$, and
condition (ii) holds vacuously for the same reason. So $X_i$ is weakly dominated, that is, $i$ has no
excuse, iff some assignment satisfies $\gamma$. Both conditions therefore hold iff $\gamma$ is
satisfiable, which is the case iff $\varphi$ is satisfiable, since $q$ and the dummy variables can be
set freely. Hence $f_s(\Gamma, X, i) = 1$ iff $\varphi$ is satisfiable.

The encoding $f_{CNF}(X, i)$ has length $d(N(L)) = O(L^2)$, and each of its bits, namely the
occurrence and sign of a variable in a clause, the value of a variable under $X$, the controlling
agent of a variable, and the queried agent, is determined by a single scan of $\varphi$. The map is
therefore computable in time $O(L^3)$. Since SAT is NP-complete and polynomial-time reductions
compose, evaluating $f_s$ with CNF goals is NP-hard.
\end{proof}

\begin{lemma}\label{lem:per-distribution}
Assume $\{f_s\}$, or a family containing it, is efficiently PAC-learnable. Then there is a polynomial
$s$ such that for every $n$ and every distribution $D$ over $\{0,1\}^{d(n)}$, there is a circuit $c$
of size at most $s(n)$ with $\Pr_{x \sim D}[c(x) \neq f_s^n(x)] \leq 1/4$.
\end{lemma}

\begin{proof}
Let $A$ be the learner, run with $\varepsilon = 1/4$ and $\delta = 1/2$. Since $f_s^n$ is a target in
the learned family, for every distribution $D$, with probability at least $1/2$ over the examples and
the internal randomness of $A$, its output $h$ satisfies $\mathrm{err}_D(h) \leq 1/4$. Hence some
fixed choice of examples and random bits produces such an $h$. Let $\langle h \rangle$ be its
description, which has length polynomial in $n$ since $A$ runs in polynomial time. By efficient
learnability, there is an evaluation algorithm $E$ computing $h(x)$ from $(\langle h \rangle, x)$ in
time $T(n)$ polynomial in $n$. For any Turing machine running in time $T(d)$ on inputs of length $d$ and outputting a single bit, there is a circuit of size $O(T(d)^2)$ computing the same function on $\{0,1\}^d$, where the constant depends only on the machine (see the proof that $\mathrm{P} \subseteq \mathrm{P/poly}$ in \citealp[Ch.~6]{arora2009computational}). Fixing the input bits $\langle h \rangle$ of this circuit as constants yields a circuit $c$ of size $O(T(n)^2)$ that takes $x$ alone as input and computes $h(x)$, so that $\Pr_{x \sim D}[c(x) \neq f_s^n(x)] \leq 1/4$. As this bound does not depend on $D$, the lemma follows.
\end{proof}

\begin{lemma}\label{lem:minimax}
Let $F : \{0,1\}^d \to \{0,1\}$, and suppose that for every distribution $D$ over $\{0,1\}^d$ there is
a circuit $c$ of size at most $s$ with $\Pr_{x \sim D}[c(x) \neq F(x)] \leq 1/4$. Then $F$ is computed
by a circuit of size $O(d \cdot s + \mathrm{poly}(d))$.
\end{lemma}

\begin{proof}
Let $\mathcal{S}$ be the finite set of circuits of size at most $s$, and consider the zero-sum game in which the row player chooses $x \in \{0,1\}^d$, the column player chooses $c \in \mathcal{S}$, and the column player receives payoff $M(x, c) = \mathbf{1}[c(x) = F(x)]$. By assumption, against every mixed strategy $D$ of the row player, the column player has a pure strategy $c$ with $\mathbb{E}_{x \sim D}[M(x, c)] \geq 3/4$. Since both strategy sets are finite, von Neumann's minimax theorem \citep{vonneumann1928} gives a mixed strategy $Q$ of the column player that guarantees this payoff against every row strategy, and in particular $\Pr_{c \sim Q}[c(x) = F(x)] \geq 3/4$ for every $x \in \{0,1\}^d$.

Let $t = \lceil 16\, d \ln 2 \rceil$, draw $c_1, \ldots, c_t$ independently from $Q$, and let
$\mathrm{MAJ}(x) = 1$ iff more than $t/2$ of $c_1(x), \ldots, c_t(x)$ equal $1$. Fix
$x \in \{0,1\}^d$, and let $Z_k = \mathbf{1}[c_k(x) = F(x)]$ for $k = 1, \ldots, t$ and
$\bar{Z} = \frac{1}{t} \sum_{k=1}^t Z_k$. The $Z_k$ are independent, take values in $\{0,1\}$, and
satisfy $\mathbb{E}[Z_k] \geq 3/4$, so $\mathbb{E}[\bar{Z}] \geq 3/4$. If $\mathrm{MAJ}(x) \neq F(x)$,
then at most half of the $c_k$ are correct on $x$, i.e.\ $\bar{Z} \leq 1/2$, and hence
$\bar{Z} - \mathbb{E}[\bar{Z}] \leq -1/4$. Hoeffding's inequality \citep{hoeffding1963} states that
for independent random variables with values in $[0,1]$ and any $a > 0$,
\[
  \Pr\big[\bar{Z} - \mathbb{E}[\bar{Z}] \leq -a\big] \leq e^{-2ta^2}.
\]
Applying it with $a = 1/4$ and using $t \geq 16\, d \ln 2$, we obtain
\begin{align*}
  \Pr\big[\mathrm{MAJ}(x) \neq F(x)\big]
    &\leq \Pr\big[\bar{Z} \leq 1/2\big] \\
    &\leq \Pr\big[\bar{Z} - \mathbb{E}[\bar{Z}] \leq -1/4\big] \\
    &\leq e^{-2t(1/4)^2} \\
    &= e^{-t/8} \\
    &\leq e^{-2d \ln 2} \\
    &= 2^{-2d}.
\end{align*}
By the union bound over all $2^d$ inputs,
\begin{align*}
  \Pr\big[\exists x \in \{0,1\}^d : \mathrm{MAJ}(x) \neq F(x)\big]
    &\leq \\
    \sum_{x \in \{0,1\}^d} \Pr\big[\mathrm{MAJ}(x) \neq F(x)\big] &\leq 2^d \cdot 2^{-2d} \\
    &= 2^{-d} < 1.
\end{align*}
Hence, with positive probability, $\mathrm{MAJ}$ equals $F$ on every input, so some fixed choice of
$c_1, \ldots, c_t$ gives a circuit $\mathrm{MAJ}$ computing $F$ exactly. As the majority of $t$ bits is computable by a circuit of size $\mathrm{poly}(t)$, $\mathrm{MAJ}$ has size
$O(t \cdot s + \mathrm{poly}(t)) = O(d \cdot s + \mathrm{poly}(d))$.
\end{proof}

With these lemmas in hand, we may now directly prove Theorem 3. Suppose $\{f_s\}$, or a family containing it, is efficiently PAC-learnable. By Lemma~\ref{lem:per-distribution}, for every $n$ and every distribution over $\{0,1\}^{d(n)}$ there is a circuit of size at most $s(n)$ approximating $f_s^n$ with error at most $1/4$, so by Lemma~\ref{lem:minimax}, $f_s^n$ is computed exactly by a circuit $C_n$ of size polynomial in $n$. Given a CNF $\varphi$ of length $L$, Lemma~\ref{lem:evalhardness} computes in polynomial time an encoding of length $d(N(L))$, depending only on $L$, whose $f_s$-label is $1$ iff $\varphi$ is satisfiable. Simulating this computation by a polynomial-size circuit on inputs of length $L$ and composing it with $C_{N(L)}$ yields a polynomial-size circuit deciding SAT on inputs of length $L$. Then SAT $\in \mathrm{P/poly}$, and with SAT being NP-complete and $\mathrm{P/poly}$ being closed under polynomial-time reductions, $\mathrm{NP} \subseteq \mathrm{P/poly}$. This argument uses only the fact that the learner succeeds under every distribution and outputs hypotheses that can be evaluated in polynomial time, so it applies to any family containing $\{f_s\}$ and to any hypothesis representation.  

\end{proof}

\subsection{Proof of Theorem 4}

\begin{proof}
    We consider games where a single agent $i$ controls all $n$ variables, so that
    $\Phi_{-i} = \emptyset$ and strategy profiles $X$ can be identified with vectors in $\{0,1\}^n$.
    These are Boolean games in their own right, so non-learnability in this setting implies
    non-learnability in general. We first show that the three notions coincide here. We note that
    $f_{w}(X, i) = 1$ iff $X$ falsifies $\gamma$ and $\gamma$ is satisfiable. Likewise, as there are
    no other agents, condition (i) of Definition~\ref{def:active} reduces to $X \not\models \gamma$,
    and condition (ii) states that $\gamma$ is satisfiable, so $f_a(X, i) = f_w(X, i)$. Finally, if
    $X \not\models \gamma$, then for any $X'_i \in \mathit{St}^\Gamma_i$, condition (i) of weak
    dominance reduces to $X'_i \models \gamma$, and condition (ii) holds vacuously. Hence $i$ has no
    excuse iff $\gamma$ is satisfiable, and $f_s(X, i) = f_w(X, i)$. For each
    $\tau \in \{a, w, s\}$, the concept class is thus $\mathcal{C}^\tau_n = \{h_\gamma : \gamma \text{ satisfiable propositional formula over } \mathbb{P}\}$ where each $h_\gamma \in \mathcal{C}^\tau_n$ is the function:

    \begin{equation*}
        h_\gamma(X, i) = [X \not\models \gamma]
    \end{equation*}

    We aim to show that $\mathrm{VCdim}(\mathcal{C}^\tau_n) = 2^n - 1$. For the lower bound, we show that $\mathcal{C}^\tau_n$ shatters any set of $k \leq 2^n - 1$ distinct strategy profiles. That is, for any $k \leq 2^n - 1$ distinct strategy profiles $X_1, \ldots, X_k$ and any binary labeling $y = (y_1, \ldots, y_k) \in \{0,1\}^k$, we exhibit a satisfiable $\gamma$ such that $h_\gamma(X_l, i) = y_l$ for all $l$. We define $term(X_l) = \bigwedge_{j=1}^{n} p_j^{X_l(p_j)}$, with $p_j^1 = p_j$ and $p_j^0 = \neg p_j$, as the unique complete term satisfied by $X_l$. We proceed by cases.

    \textbf{Case 1:} at least one $y_l = 0$. We define:

    \begin{equation*}
        \gamma = \bigvee_{\{l \,:\, y_l = 0\}} term(X_l)
    \end{equation*}

    Now, if $y_l = 0$, $X_l$ satisfies its own complete term, so $X_l \models \gamma$, giving
    $h_\gamma(X_l, i) = 0$. For $y_l = 1$, since complete terms of distinct assignments are mutually
    exclusive, $X_l$ satisfies none of the terms in $\gamma$, so $X_l \not\models \gamma$, giving
    $h_\gamma(X_l, i) = 1$. $\gamma$ is satisfiable since any $X_l$ with $y_l = 0$ witnesses this.

    \textbf{Case 2:} $y_l = 1$ for all $l$. Since $k < 2^n$, there exists an assignment $X^*$
    distinct from all $X_l$. Set $\gamma = term(X^*)$. Then every $X_l$ falsifies $\gamma$ since
    $X_l \neq X^*$ and complete terms are mutually exclusive, so $X_l \not\models \gamma$, giving
    $h_\gamma(X_l, i) = 1$. $\gamma$ is satisfiable since $X^* \models \gamma$.

    In both cases we find a satisfiable $\gamma$ realizing the labeling $y$, so
    $\mathrm{VCdim}(\mathcal{C}^\tau_n) \geq 2^n - 1$. For the upper bound, the domain contains only
    $2^n$ profiles, and shattering all of them would require the labeling that assigns $1$ to every
    profile, i.e.\ a $\gamma$ falsified by every assignment, contradicting satisfiability. Hence
    $\mathrm{VCdim}(\mathcal{C}^\tau_n) = 2^n - 1$.

    By the fundamental theorem of statistical learning \citep[Theorem~6.8]{Shalev-Shwartz_2014},
    every learner for $\mathcal{C}^\tau_n$ requires at least
    $C\,(\mathrm{VCdim}(\mathcal{C}^\tau_n) + \log(1/\delta))/\varepsilon$ examples for a universal
    constant $C > 0$. In particular, for fixed sufficiently small $\varepsilon$ and $\delta$, it
    requires $\Omega(2^n)$ examples, which is not bounded by any polynomial in $n$. Hence the family
    $\mathcal{C}^\tau = (\mathcal{C}^\tau_n)$ is not PAC-learnable for $\tau \in \{a, w, s\}$. Since
    this bound concerns only the number of examples, it holds regardless of the learner's running
    time and of the representation of its hypotheses.
\end{proof}

% Check whether the conference requires a reproducibility checklist to be included in the paper.
% If so, you can uncomment the following line and ajust the path to include it.

\end{document}